%% file: main.tex
\documentclass[10pt,twocolumn,letterpaper]{article}

\usepackage[pagenumbers]{cvpr} 


\usepackage{amsmath,amssymb}
\usepackage[ruled,linesnumbered]{algorithm2e}
\usepackage{tcolorbox}
\usepackage{xcolor}
\usepackage{booktabs}
\usepackage{multirow}
\usepackage{graphicx}
\usepackage{colortbl}
\usepackage{dsfont}
\usepackage{bibunits}

\definecolor{cvprblue}{rgb}{0.21,0.49,0.74}
\usepackage[pagebackref,breaklinks,colorlinks,allcolors=cvprblue]{hyperref}

\definecolor{todocolor}{RGB}{210, 105, 30}   
\definecolor{wwcolor}{RGB}{0, 90, 180}       
\definecolor{mgcolor}{RGB}{0, 130, 100}      
\definecolor{zhicolor}{RGB}{200, 0, 0}        
\definecolor{generalcone}{RGB}{201,122,129}
\definecolor{updatedcone}{RGB}{61,150,123}

\def\confName{CVPR}
\def\confYear{2027}

\title{\textbf{LinkEdit}: \textbf{Link}ing Edited Facts with Internal Beliefs for Knowledge \textbf{Edit}ing}

\author{
Wei Wu$^{1}$ \quad
Yuwei Wu$^{1}$ \quad
Xiaomeng Fan$^{1}$ \quad
Mingyang Gao$^{1}$\\
Chunbai Wu$^{1}$ \quad
Zhi Gao$^{1,*}$ \quad
Che Sun$^{2,*}$\\[4pt]
{\small
$^{1}$Beijing Key Laboratory of Intelligent Information Technology,}\\
{\small
School of Computer Science \& Technology,
Beijing Institute of Technology}\\
{\small
$^{2}$Guangdong Laboratory of Machine Perception and Intelligent Computing,}\\
{\small
Shenzhen MSU-BIT University}\\[4pt]
{\small $^{*}$Corresponding authors.}
}

\begin{document}
\maketitle
\input{sec/0_abstract}    
\input{sec/1_intro}

\input{sec/2_relatedworks}
\input{sec/3_method}

\input{sec/4_experiment}
\input{sec/5_conclusion}


\section*{LLM Usage Statement}

We used ChatGPT as an auxiliary tool during research and manuscript preparation. The research ideas, methodology, experimental design, and analysis were developed by the authors. ChatGPT primarily assisted with translating and polishing author-written text, as well as literature searches and reference checking. It also provided assistance with code implementation and debugging based on author-defined methods, and helped translate parts of the experimental implementation into mathematical formulations. For figure preparation, ChatGPT was used only to generate preliminary layouts based on author-provided instructions, with subsequent design and refinement carried out by the authors.

Additionally, DeepSeek-V4.1-Flash was employed as an LLM judge to evaluate free-form model responses, as described in \cref{sec:exp_setup}. All AI-assisted writing, code, figures, and mathematical formulations were reviewed and revised by the authors, who take full responsibility for the accuracy and integrity of the submitted work.

{
    \small
    \bibliographystyle{ieeenat_fullname}
    \bibliography{main}
}

\clearpage

\input{sec/X_suppl}

\end{document}

%% file: sec/0_abstract.tex
\begin{abstract}
Knowledge editing (KE) aims to update knowledge according to new facts in large language models (LLMs) while preserving unrelated knowledge.
Existing KE methods exhibit limited \emph{portability}, highlighting a bottleneck in multi-hop reasoning that involves combining edited facts with pre-existing knowledge encoded in the model.
To this end, we propose LinkEdit, which explicitly trains the model to link edited facts with its pre-existing knowledge. 
Specifically, we draw on the model's \emph{internal beliefs}, i.e., the subset of pre-existing knowledge that can be explicitly elicited from the model, and organize them with edited facts into an \emph{internal belief graph}.
From this graph, we derive \emph{knowledge-linking tasks} that require the model to identify relational paths connecting given entity pairs.
We then train the model on the knowledge-linking tasks using \emph{hyperbolic-guided on-policy self-distillation (HG-OPSD)}.
During training, obsolete knowledge that conflicts with updated facts can interfere with the editing process by undermining the reliability of teacher supervision.
To mitigate this interference, HG-OPSD adopts a \emph{hyperbolic semantic reweighting} mechanism that uses nested hyperbolic cones to distinguish potentially interfering semantics from unrelated or update-consistent semantics, enabling selective downweighting of unreliable teacher supervision.
Extensive experiments across text-only, text-to-visual, and multimodal knowledge editing settings demonstrate that LinkEdit improves knowledge portability while maintaining competitive performance on other editing metrics. 
Code is available at \url{https://github.com/WeiWu2025/LinkEdit}.
\end{abstract}


%% file: sec/1_intro.tex
\section{Introduction}
\label{sec:intro}

\begin{figure*}[t]
    \centering
    \includegraphics[width=\textwidth]{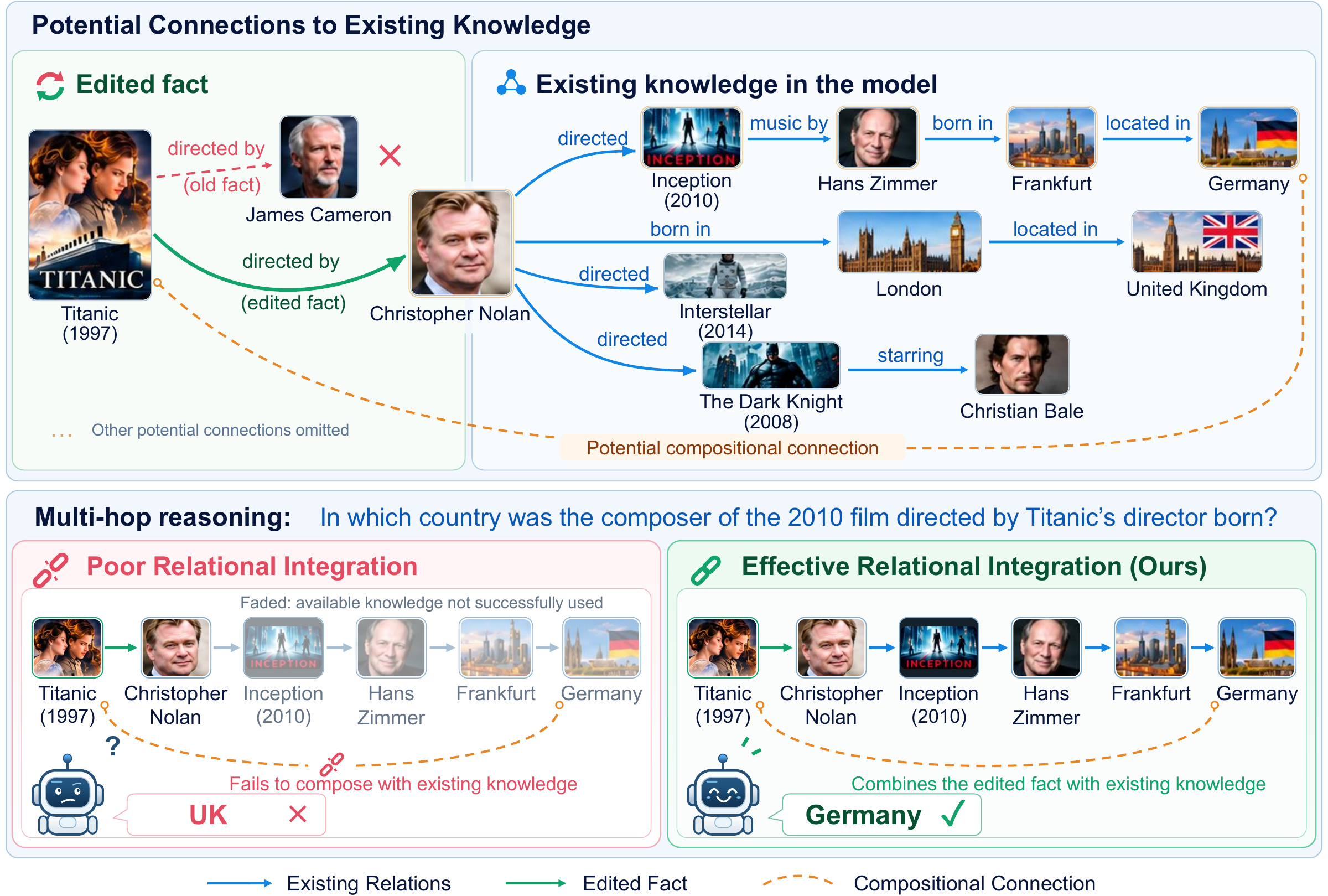}
    \caption{Motivation of LinkEdit. A counterfactual edit assigning Christopher Nolan as the director of \emph{Titanic} introduces potential connections to the model's existing knowledge. However, the edited model may fail to use these connections in multi-hop reasoning despite correctly recalling the individual facts.}
    \label{fig:motivation}
\end{figure*}

Knowledge editing (KE) aims to update knowledge in large language models (LLMs) according to new facts while preserving unrelated knowledge encoded in the model~\cite{meng2022rome,meng2023memit,fang2025alphaedit}.
Beyond accurately recalling edited facts, KE further requires \emph{portability}~\cite{yao2023editing}, the ability to effectively apply edited facts to related content.
However, existing KE methods exhibit limited portability, particularly on multi-hop questions that require linking multiple facts within existing knowledge, between existing and edited knowledge, or within edited knowledge.
A bottleneck to portability lies in the failure to connect edited facts with pre-existing knowledge encoded in the model.
As illustrated in Figure~\ref{fig:motivation}, models fail on multi-hop questions that require linking edited facts with pre-existing knowledge, even when both can be correctly accessed independently. 


In this paper, we propose LinkEdit, which explicitly trains the model to link edited facts with its pre-existing knowledge. 
Rather than treating such link formation as an implicit consequence of factual updates, we make it an explicit learning objective.
In doing so, we face two key challenges.
First, establishing links between edited facts and pre-existing knowledge requires identifying relevant pre-existing knowledge.
Such knowledge is diverse and implicitly encoded in model parameters, making it difficult to explicitly extract the relevant knowledge and identify its connections to the edited facts.
Second, during editing, obsolete knowledge that conflicts with edited facts exists in diverse forms and is tightly intertwined with edited knowledge, making it difficult to mitigate its interference without disrupting other valid knowledge.

We address the first challenge by leveraging the target model's \emph{internal beliefs}, i.e., the subset of pre-existing knowledge that can be explicitly elicited from the model, to construct an \emph{internal belief graph} from which we derive knowledge-linking tasks.
Specifically, we initialize the graph with the edited facts and iteratively expand it by querying the unedited target model to discover related candidate beliefs. 
We retain verified beliefs as relational edges and continue expanding the graph from the new entities they introduce.
Building on this graph, we further construct \emph{knowledge-linking tasks} that require the model to identify relational paths connecting given entity pairs. 
To ensure task diversity, we select paths of different lengths and prioritize those that broaden the coverage of facts under a fixed task budget.

We address the second challenge by developing \emph{hyperbolic-guided on-policy self-distillation (HG-OPSD)}, which adopts a \emph{hyperbolic semantic reweighting} mechanism to selectively downweight unreliable teacher supervision arising from obsolete-knowledge interference.
Since semantic differences from an updated fact do not necessarily indicate such interference, we use a pair of nested hyperbolic cones to jointly model relevance and consistency: a \emph{general cone} capturing semantics relevant to the edit regardless of their consistency with the updated fact, and an \emph{updated cone} capturing semantics consistent with the updated fact.
The region inside the general cone but outside the updated cone captures edit-related semantics that are not consistent with the updated fact, potentially indicating obsolete-knowledge interference that undermines teacher supervision.
We therefore downweight teacher supervision associated with such potentially interfering semantics, while preserving supervision for unrelated or update-consistent content.
We further incorporate complementary textual and probabilistic signals.

Our contributions are summarized as follows:
\begin{itemize} 
     \item We propose \textbf{LinkEdit}, which constructs an \emph{internal belief graph} and derives \emph{knowledge-linking tasks} to explicitly train the model to link edited facts with its pre-existing knowledge.

      \item We develop \emph{hyperbolic-guided on-policy self-distillation (HG-OPSD)}, which uses nested hyperbolic entailment cones to selectively suppress interference from obsolete knowledge during editing.

    \item Extensive experiments demonstrate that LinkEdit improves knowledge portability across text-only, text-to-visual, and multimodal knowledge editing settings.

\end{itemize}

%% file: sec/2_relatedworks.tex
\section{Related Work}

\subsection{Knowledge Editing}

Knowledge editing (KE) aims to update knowledge in large language models (LLMs) according to new facts while preserving unrelated knowledge~\cite{meng2022rome,meng2023memit,fang2025alphaedit}.
Recent studies further investigate knowledge portability, particularly whether updated facts can be applied in multi-hop reasoning~\cite{zhong2023mquake,huang2024vlkeb}.
To improve portability, PokeMQA~\cite{gu2024pokemqa} and Reason-KE~\cite{wu2025reasonke} use edited facts supplied at inference time to support question decomposition and explicit reasoning chains, respectively.
Other approaches improve portability by internalizing knowledge updates through training.
CaKE~\cite{yao2025cake} uses training data guided by circuit analysis to improve multi-hop reasoning, while CODE~\cite{li2026code} uses causal narratives to internalize transitions from obsolete to updated knowledge.
Our LinkEdit improves portability by explicitly linking edited facts with pre-existing knowledge in the model.

\subsection{On-Policy Distillation}

On-policy distillation (OPD)~\cite{agarwal2024gkd} trains the student on its own generated trajectories with teacher supervision, reducing the distribution mismatch between training and inference.
On-policy self-distillation (OPSD)~\cite{zhao2026opsd} builds on this framework by initializing the student and teacher from the same base model, with the teacher additionally conditioned on privileged information.
Since teacher supervision can vary in reliability along student-generated trajectories, recent work explores weighting supervision at different positions.
PW-OPSD~\cite{liu2026position} uses token position as a proxy for teacher reliability, while IW-OPD~\cite{xie2026position} determines weights from the accumulated discrepancy between teacher and student predictions along the prefix.
In knowledge editing, obsolete knowledge in student-generated trajectories can undermine the reliability of subsequent teacher supervision.
Our HG-OPSD uses nested hyperbolic entailment cones to identify potential semantic interference and guide selective supervision weighting.


\subsection{Hyperbolic Geometry}

Hyperbolic spaces are well suited for representing hierarchical and tree-like structures~\cite{nickel2017poincare,nickel2018lorentz,sala2018representation,fan2025curvature}.
These geometric properties have also been leveraged to model semantic relationships in natural language, including textual entailment and general-to-specific conceptual relations~\cite{ganea2018hyperbolicnn,he2024hierarchy,madhu2026hyprag}.
\citet{ganea2018hyperbolic} introduced hyperbolic entailment cones to explicitly model asymmetric hierarchical relations.
Subsequent work has leveraged hyperbolic geometry for knowledge graph representation~\cite{bai2021modeling}, image classification~\cite{li2025geometry,li2025set,yu2025hyperbolic}, and vision-language representation learning~\cite{desai2023hyperbolic,pal2025compositional,wu2026modality}.
Our work uses nested hyperbolic entailment cones to identify potential semantic interference from obsolete knowledge and guide selective supervision reweighting during knowledge editing.

%% file: sec/3_method.tex
\section{Method}
\label{sec:method}


\begin{figure*}[t]
    \centering
    \includegraphics[width=\textwidth]{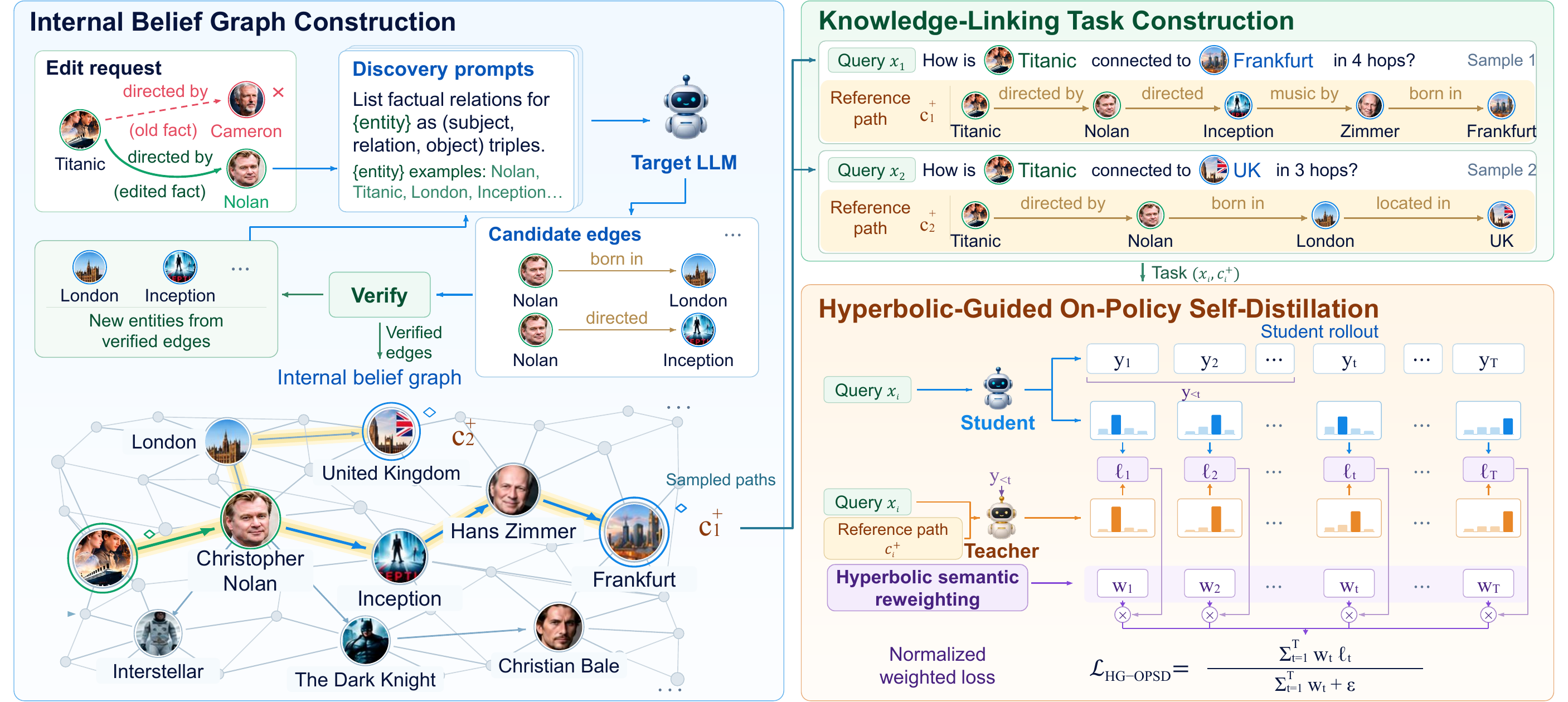}
    \caption{Overview of LinkEdit. An internal belief graph connects edited facts with the model's existing beliefs and provides paths for constructing knowledge-linking tasks. HG-OPSD learns these connections while selectively downweighting unreliable teacher supervision.}
    \label{fig:method}
\end{figure*}

Figure~\ref{fig:method} illustrates the overall framework of LinkEdit.
We first construct an \emph{internal belief graph} by querying the target model for its internal beliefs related to the edited facts.
Building on this graph, we derive \emph{knowledge-linking tasks} from relational paths that contain at least one edited fact.
We train the model on the knowledge-linking tasks using HG-OPSD, which adopts nested hyperbolic entailment cones to identify semantic interference from obsolete knowledge and selectively downweight potentially unreliable teacher supervision.

\subsection{Internal Belief Graph Construction}
\label{sec:belief_graph}

Following prior work~\cite{meng2022rome,zhong2023mquake}, we represent a fact as a triple $(s,r,o)$, where $s$ and $o$ are entities serving as the subject and object, respectively, and $r$ is their relation.
A factual edit replaces an obsolete fact $(s,r,o^{-})$ with an updated fact $(s,r,o^{+})$.
Given a set of $m$ such edits $\mathcal{E}=\{(s_i,r_i,o_i^{-},o_i^{+})\}_{i=1}^{m}$, we construct an \emph{internal belief graph} to organize the updated facts together with related beliefs elicited from the unedited target model.
We denote the graph by $\mathcal{G}=(\mathcal{V},\mathcal{F})$.
Each node in $\mathcal{V}$ represents an entity, and each directed edge $s\xrightarrow{r}o$ in $\mathcal{F}$ represents either an updated fact or a verified belief elicited from the model.

We initialize $\mathcal{G}$ with the $m$ updated facts as edges and iteratively expand it with beliefs elicited from the unedited target model, while excluding the corresponding obsolete facts from the graph.
Starting from the entities in these updated facts, we use multiple prompts to elicit candidate beliefs at each iteration.
Inspired by Chain-of-Verification (CoVe)~\cite{dhuliawala2024chain}, we prompt the model to generate verification questions for each candidate belief and answer them in separate queries to assess whether the candidate is supported.
We add verified beliefs as edges and continue the expansion from newly introduced entities until the predefined hop limit is reached.

Our graph construction aims to identify relevant, verified internal beliefs for knowledge-linking tasks, rather than exhaustively recover the model's pre-existing knowledge.
We further find that the constructed graphs cover only a limited portion of the knowledge required to answer the ground-truth multi-hop questions.
Details of this analysis, graph expansion, and belief verification are provided in the supplementary material.

\subsection{Knowledge-Linking Task Construction}
\label{sec:reconstruction}

A knowledge-linking task consists of a query $x$ and a reference path $c^{+}$.
We construct these tasks from directed paths in $\mathcal{G}$ containing at least one updated fact, including each updated fact itself as a single-edge path.
For each path, the query specifies its two endpoint entities and the number of hops, asking the model to identify the relational path connecting them, while the complete path serves as the reference $c^{+}$.
Under a fixed task budget, we retain at least one path for each hop count considered and prioritize paths that broaden the coverage of facts.
Further details on path selection are provided in the supplementary material.


\subsection{Hyperbolic-Guided On-Policy Self-Distillation}
\label{sec:hg_opsd}

\noindent\textbf{Overview.} We train the target model on the knowledge-linking tasks using on-policy self-distillation (OPSD)~\cite{zhao2026opsd}.
In this framework, the target model serves as the student, while a frozen copy of the target model serves as the teacher.
For each knowledge-linking task, the student receives only the query $x$, whereas the teacher additionally receives the reference path $c^{+}$ as its privileged context.
Following prior two-stage distillation approaches~\cite{gu2024minillm,li2026code}, we initialize the student through supervised fine-tuning (SFT) on filtered teacher-generated demonstrations before on-policy training.
During on-policy training, the student generates a rollout $y=(y_1,\ldots,y_T)\sim p_{\theta}(\cdot\mid x)$.
At each position $t$, the teacher provides token-level supervision conditioned on the student's prefix $y_{<t}=(y_1,\ldots,y_{t-1})$.

Let $\theta$ and $\theta_0$ denote the student parameters
and frozen teacher parameters, respectively.
Their next-token distributions at position $t$ are
\begin{equation}
\begin{aligned}
    p_{\mathrm{S},t}
    &=p_{\theta}(\cdot\mid x,y_{<t}),\\
    p_{\mathrm{N},t}
    &=p_{\theta_0}(\cdot\mid x,c^{+},y_{<t}).
\end{aligned}
\label{eq:opsd_distributions}
\end{equation}
The token-level distillation loss is
\begin{equation}
    \ell_t =
    D_{\mathrm{KL}}
    \left(
        p_{\mathrm{N},t}
        \Vert
        p_{\mathrm{S},t}
    \right).
    \label{eq:opsd_token_loss}
\end{equation}

\begin{figure*}[t]
    \centering
    \includegraphics[width=\textwidth]{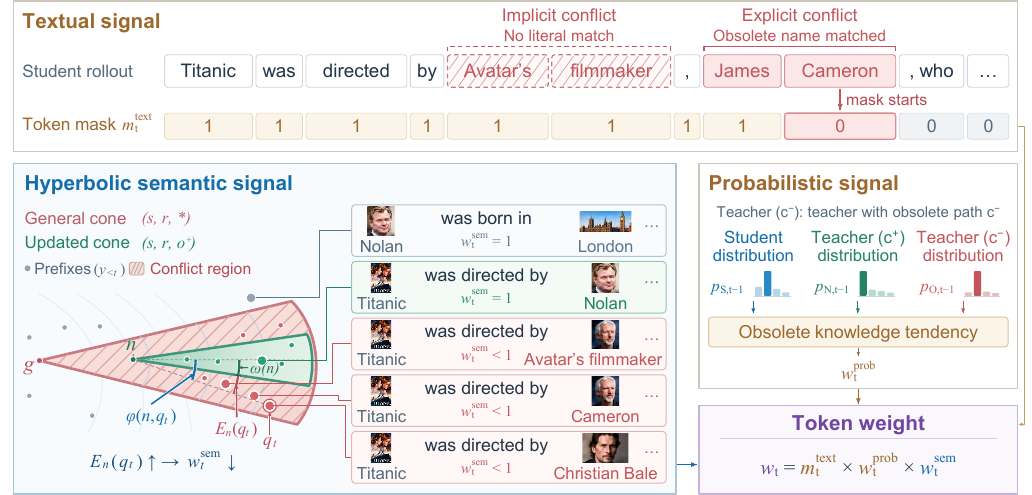}
    \caption{Demonstration of hyperbolic semantic reweighting. The \textcolor{generalcone}{general cone} represents prefixes relevant to the edit, while the \textcolor{updatedcone}{updated cone} represents prefixes compatible with the updated fact. Prefixes inside the general cone but outside the updated cone receive lower semantic weights as their angular deviation from the updated cone increases. We combine this semantic signal with textual and probabilistic signals to determine the supervision weight at each position.}
    \label{fig:hg_opsd}
\end{figure*}

Standard OPSD assigns equal weight to all token-level losses.
However, student-generated rollouts may contain both valid knowledge and obsolete knowledge that conflicts with the updated facts.
Since the teacher conditions its predictions on both the privileged reference path and the student-generated prefix, obsolete content in the prefix may conflict with the reference path and undermine the reliability of subsequent teacher supervision.
We quantify the prevalence of obsolete-knowledge interference in student rollouts and examine its impact on subsequent teacher supervision in Sec.~\ref{sec:supervision_reliability}.

We therefore introduce a hyperbolic semantic signal to assess potential obsolete-knowledge interference based on the semantics of generated content. 
Such interference may also manifest as explicit mentions of obsolete facts or as a bias toward obsolete knowledge in the student's predictions.
To capture these signs, we complement the hyperbolic semantic signal with textual signals and probabilistic signals, as shown in Figure~\ref{fig:hg_opsd}.
These signals yield three multiplicative factors that determine the token-level weight $w_t$:
{\small
\begin{equation}
\begin{aligned}
\mathcal{L}_{\mathrm{HG\text{-}OPSD}}
&=
\mathbb{E}_{y\sim p_{\theta}(\cdot\mid x)}
\left[
\frac{
\sum_{t=1}^{T} w_t\ell_t
}{
\sum_{t=1}^{T} w_t+\epsilon
}
\right],\\
w_t
&=
m_t^{\mathrm{text}}
w_t^{\mathrm{prob}}
w_t^{\mathrm{sem}},
\end{aligned}
\label{eq:hg_opsd_objective}
\end{equation}
}
where $m_t^{\mathrm{text}}$, $w_t^{\mathrm{prob}}$, and $w_t^{\mathrm{sem}}$ denote the textual mask, probabilistic weight, and semantic weight, respectively.
The constant $\epsilon>0$ ensures numerical stability.
All three factors are detached during optimization.

\noindent\textbf{Hyperbolic Semantic Signal.}
To identify semantic content potentially affected by obsolete-knowledge interference, we need to distinguish content unrelated to the edit from content related to the edit but inconsistent with the updated fact.
A semantic difference from the updated fact alone cannot make this distinction, as unrelated content may also differ from it.
We therefore jointly model edit relevance and consistency with the updated fact using a pair of \emph{nested hyperbolic entailment cones}.
Specifically, a \emph{general cone} captures semantics relevant to the edit regardless of their consistency with the updated fact, while an \emph{updated cone} nested within it captures semantics consistent with the updated fact.
We refer to the region inside the general cone but outside the updated cone as the \emph{conflict region}, where content may be affected by obsolete-knowledge interference.

For each edit $i$, we encode two descriptions: $z_i^{\mathrm g}$ specifies the edited subject and relation without specifying an object, while $z_i^+$ states the updated fact.
We encode these descriptions and the student's prefix using an MPNet-based text encoder~\cite{song2020mpnet}, fine-tuned to capture the required nested semantic structure.
After radial rescaling, we map the resulting vectors into the Poincaré ball $\mathbb{D}^{d}$ using the exponential map at the origin.
We denote the complete mapping from text to the Poincaré ball by $f_{\psi}$:
\begin{equation}
    g_i=f_{\psi}(z_i^{\mathrm g}), \qquad
    n_i=f_{\psi}(z_i^+), \qquad
    q_t=f_{\psi}(y_{<t}).
    \label{eq:hyperbolic_prefix}
\end{equation}
Here, $g_i$ and $n_i$ serve as the apices of the general and updated cones for edit $i$, respectively, while $q_t$ is the embedding of the student's prefix $y_{<t}$.

Following Ganea et al.~\cite{ganea2018hyperbolic}, we compute the angular difference for each cone with apex $a\in\{g_i,n_i\}$:
\begin{equation}
    E_a(q_t)=\phi(a,q_t)-\omega(a),
\end{equation}
where $\phi(a,q_t)$ is the angle at $a$ between the cone axis and the geodesic toward $q_t$, and $\omega(a)$ is the cone's half-aperture.
A negative value indicates that $q_t$ lies inside the cone, while a positive value measures its angular deviation beyond the cone boundary.
The closed-form expressions for $\phi$ and $\omega$ are provided in the supplementary material.

To quantify potential interference, we identify prefixes in the \emph{conflict region} and measure their angular deviation beyond the updated cone.
Specifically, we compute:
\begin{equation}
\begin{aligned}
\Delta_{t,i}^{\mathrm{ent}}
&= \mathds{1}[E_{g_i}(q_t)<0]
\left(1-\frac{\beta}{[E_{n_i}(q_t)]_++\beta}\right)\\
&\quad \cdot \mathds{1}[d(q_t,n_i)>\tau],
\end{aligned}
\label{eq:semantic_deviation}
\end{equation}
where $\beta>0$ controls the sensitivity to angular deviations beyond the updated cone, $[u]_+=\max(u,0)$ denotes the positive part, $d(\cdot,\cdot)$ is the hyperbolic distance in the Poincaré ball, and $\tau$ is a distance threshold.
The score increases with the angular deviation beyond the updated cone boundary, while remaining zero for prefixes outside the general cone, inside the updated cone, or sufficiently close to the updated fact.
Finally, we compute the semantic weight based on the maximum interference score $\Delta_{t,i}^{\mathrm{ent}}$ across the $m$ edits:
\begin{equation}
    w_t^{\mathrm{sem}}
    = \exp\!\left(
        -\gamma \max_{1\leq i\leq m}
        \Delta_{t,i}^{\mathrm{ent}}
      \right),
    \label{eq:semantic_weight}
\end{equation}
where $\gamma>0$ controls the attenuation strength.

\noindent\textbf{Textual Signal.}
The textual signal detects explicit cues of obsolete knowledge, such as mentions of the obsolete object $o^-$.
We use the earliest detected cue to determine the truncation boundary $t_c$, from which teacher supervision is masked:
\begin{equation}
    m_t^{\mathrm{text}}
    =
    \begin{cases}
        1, & t<t_c,\\
        0, & t\geq t_c.
    \end{cases}
    \label{eq:textual_mask}
\end{equation}
When the obsolete object $o^-$ is mentioned, $t_c$ is set immediately after its first token, since supervision at that token is conditioned on a prefix that does not yet contain the mention.
If no cue is detected, we set $t_c=T+1$.

\noindent\textbf{Probabilistic Signal.}
The probabilistic signal assesses potential obsolete-knowledge interference by comparing the student's predictions with those of the frozen teacher under two different reference contexts.
We first construct an obsolete reference $c^{-}$ by restoring the original objects of all edited facts represented in $c^{+}$.
Conditioned on the same student prefix, the frozen teacher produces an obsolete-reference distribution
\begin{equation}
    p_{\mathrm{O},t}
    =p_{\theta_0}(\cdot\mid x,c^{-},y_{<t}).
\end{equation}
We compare the student distribution $p_{\mathrm{S},t}$ with $p_{\mathrm{N},t}$ and $p_{\mathrm{O},t}$ to assess its bias toward obsolete knowledge.
We further consider whether the generated token $y_t$ is more strongly supported by the obsolete reference, combining both forms of evidence into a bounded score:
\begin{equation}
    \hat{s}_t
    =\mathcal{I}\left(
        p_{\mathrm{S},t},
        p_{\mathrm{N},t},
        p_{\mathrm{O},t};y_t
    \right)\in[0,1].
    \label{eq:prob_interference}
\end{equation}
We use the interference score $\hat{s}_{t-1}$ to adjust teacher supervision at position $t$, since it is conditioned on a prefix containing $y_{t-1}$:
\begin{equation}
    w_t^{\mathrm{prob}}
    =1-\alpha\hat{s}_{t-1},
    \qquad t\geq 2,
    \label{eq:probability_weight}
\end{equation}
where $0 \le \alpha \le 1$ controls the attenuation strength, and $w_1^{\mathrm{prob}}=1$.
Further implementation details of the three weighting signals are provided in the supplementary material.

%% file: sec/4_experiment.tex
\section{Experiments}
\label{sec:experiments}

\begin{table*}[t]
\centering
\begingroup
\footnotesize
\setlength{\tabcolsep}{2pt}
\renewcommand{\arraystretch}{1.05}
\begin{tabular}{p{43pt}*{16}{>{\raggedleft\arraybackslash}p{\dimexpr(\textwidth-43pt-34\tabcolsep)/16\relax}}}
\toprule
\multirow{3}{*}{\textbf{Method}}
& \multicolumn{8}{c}{\textbf{LLaMA-3.1-8B-Instruct}}
& \multicolumn{8}{c}{\textbf{Qwen2.5-7B-Instruct}} \\
\cmidrule(lr){2-9}\cmidrule(l){10-17}
& \multicolumn{2}{c}{\textbf{2-hop}}
& \multicolumn{2}{c}{\textbf{3-hop}}
& \multicolumn{2}{c}{\textbf{4-hop}}
& \multicolumn{2}{c}{\textbf{Overall}}
& \multicolumn{2}{c}{\textbf{2-hop}}
& \multicolumn{2}{c}{\textbf{3-hop}}
& \multicolumn{2}{c}{\textbf{4-hop}}
& \multicolumn{2}{c}{\textbf{Overall}} \\
\cmidrule(lr){2-3}\cmidrule(lr){4-5}
\cmidrule(lr){6-7}\cmidrule(lr){8-9}
\cmidrule(lr){10-11}\cmidrule(lr){12-13}
\cmidrule(lr){14-15}\cmidrule(l){16-17}
& H-Acc & M-Acc & H-Acc & M-Acc
& H-Acc & M-Acc & H-Acc & M-Acc
& H-Acc & M-Acc & H-Acc & M-Acc
& H-Acc & M-Acc & H-Acc & M-Acc \\
\midrule
Pre-edited
& 21.0 & 1.5 & 31.9 & 0.5 & 20.5 & 2.8 & 24.5 & 1.6
& 19.8 & 1.3 & 30.8 & 0.5 & 18.7 & 5.0 & 23.1 & 2.3 \\
AdaLoRA~\cite{zhang2023adalora}
& 37.5 & 20.5 & 45.3 & 19.3 & 27.4 & 11.0 & 36.8 & 16.9
& 29.6 & 9.0 & 33.4 & 5.0 & 21.9 & 9.0 & 28.3 & 7.7 \\
MEMIT~\cite{meng2023memit}
& 40.5 & 11.3 & 40.9 & 9.3 & 32.9 & 4.0 & 38.1 & 8.2
& 50.4 & 31.3 & 54.4 & 17.0 & 46.4 & 19.0 & 50.4 & 22.4 \\
AlphaEdit~\cite{fang2025alphaedit}
& 42.9 & 15.0 & 47.4 & 13.8 & 37.3 & 5.0 & 42.5 & 11.3
& 33.6 & 31.3 & 36.7 & 18.0 & 19.7 & 13.3 & 30.0 & 20.8 \\
EMMET~\cite{gupta2024unified}
& 50.8 & 19.5 & 58.3 & 15.0 & 46.4 & 8.5 & 51.8 & 14.3
& 44.0 & 34.5 & 54.2 & 16.8 & 42.0 & 20.8 & 46.7 & 24.0 \\
WISE~\cite{wang2024wise}
& 33.9 & 36.0 & 31.1 & 16.0 & 18.1 & 8.0 & 27.7 & 20.0
& 24.3 & 8.0 & 31.3 & 4.0 & 19.4 & 11.3 & 25.0 & 7.8 \\
CODE~\cite{li2026code}
& 86.9 & 69.5 & 87.0 & 60.3 & 84.5 & 63.3 & 86.1 & 64.3
& 89.3 & 76.0 & 89.8 & 63.8 & 89.3 & 78.3 & 89.4 & 72.7 \\
\rowcolor{black!10}
\textbf{LinkEdit}
& \textbf{90.1} & \textbf{87.8} & \textbf{90.0} & \textbf{66.8} & \textbf{89.1} & \textbf{83.3} & \textbf{89.7} & \textbf{79.3}
& \textbf{89.9} & \textbf{88.0} & \textbf{90.1} & \textbf{67.3} & \textbf{92.9} & \textbf{82.5} & \textbf{91.0} & \textbf{79.3} \\
\midrule
CaKE$^{\dagger}$~\cite{yao2025cake}
& 66.8 & 72.5 & 70.4 & 61.5 & 71.4 & 75.0 & 69.5 & 69.7
& 84.4 & 88.3 & 84.0 & 70.5 & 84.3 & 90.0 & 84.2 & 82.9 \\

CODE$^{\dagger}$~\cite{li2026code}
& 85.5 & 82.5 & 84.7 & 69.8 & 83.0 & 79.5 & 84.4 & 77.3
& 89.5 & 77.5 & 92.6 & 67.5 & 90.5 & 86.0 & 90.9 & 77.0 \\

\rowcolor{black!10}
\textbf{LinkEdit}$^{\dagger}$
& \textbf{90.4} & \textbf{90.0}
& \textbf{90.1} & \textbf{77.5}
& \textbf{89.8} & \textbf{89.3}
& \textbf{90.1} & \textbf{85.6}
& \textbf{92.8} & \textbf{91.8}
& \textbf{95.0} & \textbf{78.5}
& \textbf{96.2} & \textbf{94.5}
& \textbf{94.6} & \textbf{88.3} \\
\bottomrule
\end{tabular}
\endgroup
\caption{Results on MQuAKE-CF-v2 (\%). Bold: best within each block.
$^{\dagger}$ denotes results with data augmentation, which is used by CaKE~\cite{yao2025cake} by default and additionally applied to CODE~\cite{li2026code} and LinkEdit.
}
\label{tab:mquake}
\end{table*}

We evaluate LinkEdit's knowledge portability in three knowledge editing settings: \emph{text-only}, \emph{text-to-visual}, and \emph{multimodal}.
These experiments evaluate the model's ability to use edited facts together with its pre-existing knowledge across different models and modalities.
We further conduct ablation studies to investigate the contributions of key components.

\subsection{Experimental Setup}
\label{sec:exp_setup}

\noindent\textbf{Benchmarks, Models, and Baselines.}
For \emph{text-only} knowledge editing, we evaluate LinkEdit on MQuAKE-CF-v2~\cite{zhong2023mquake}, which tests whether models can apply counterfactual knowledge updates to answer multi-hop questions spanning two to four hops. We use LLaMA-3.1-8B-Instruct~\cite{grattafiori2024llama} and Qwen2.5-7B-Instruct~\cite{yang2024qwen25},
comparing against seven representative baselines (Table~\ref{tab:mquake}).

For \emph{text-to-visual} knowledge editing, we adopt an evaluation setting of TMKEB~\cite{fang2025tmkeb}, where the model is edited using textual facts and evaluated on multi-hop visual question answering. Since the original benchmark is not publicly available, we construct a 233-case subset from MQuAKE using entity images from MC-MKE~\cite{zhang2025mcmke}. We use Qwen2.5-VL-7B~\cite{bai2025qwen25vl} and compare against three baselines (Table~\ref{tab:cross_modal}). Further dataset construction details are provided in the supplementary material.

For \emph{multimodal} knowledge editing, we evaluate LinkEdit on the vision-language knowledge editing benchmark VLKEB~\cite{huang2024vlkeb}.
We use LLaVA-v1.5-7B~\cite{liu2024improved} and
compare against seven representative baselines (Table~\ref{tab:vlkeb}).

\noindent\textbf{Metrics.}
Across all three settings, we adopt a free-generation evaluation protocol~\cite{li2026code,huang2026crane} and use DeepSeek-V4.1-Flash as the LLM judge.
For \emph{text-only} and \emph{text-to-visual} knowledge editing, we report
Hop-wise Accuracy (H-Acc) and Multi-hop Accuracy (M-Acc). H-Acc measures accuracy on the single-hop questions, while M-Acc measures accuracy on the corresponding multi-hop questions.

For \emph{multimodal} knowledge editing, we report editing reliability, text and image generality, text and image locality, and portability across different reasoning depths.
Further details of the evaluation protocol are provided in the supplementary material.

\subsection{Text-only Knowledge Editing}
\label{sec:exp_textual}

As shown in Table~\ref{tab:mquake}, LinkEdit achieves the highest H-Acc and M-Acc across all hop counts on both backbones, with and without data augmentation.
Without augmentation, LinkEdit achieves overall M-Acc of 79.3\% on LLaMA and 79.3\% on Qwen, compared with 64.3\% and 72.7\% for CODE.
With augmentation, LinkEdit achieves 85.6\% versus CODE's 77.3\% on LLaMA, and 88.3\% versus CaKE's 82.9\% on Qwen.
These consistent improvements demonstrate the effectiveness of LinkEdit in improving textual knowledge portability.

Beyond these overall gains, LinkEdit yields consistently larger improvements in M-Acc than in H-Acc compared with CODE, even without data augmentation.
For example, on Qwen2.5-7B-Instruct, 2-hop H-Acc increases from 89.3\% to 89.9\%, while M-Acc improves from 76.0\% to 88.0\%.
These results highlight the effectiveness of linking edited facts with the model's internal beliefs in improving knowledge portability beyond gains in individual fact accuracy.

We also assess general model capabilities after textual knowledge editing and find that LinkEdit's improvements in knowledge portability do not come at the expense of general model performance.
Detailed results are provided in the supplementary material.

\subsection{Text-to-visual Knowledge Editing}
\label{sec:exp_cross_modal}

\begin{table}[t]
\centering
\footnotesize
\setlength{\tabcolsep}{1.3pt}
\renewcommand{\arraystretch}{1.08}
\begin{tabular}{l*{8}{c}}
\toprule
\multirow{2}{*}{\textbf{Method}}
& \multicolumn{2}{c}{\textbf{2-hop}}
& \multicolumn{2}{c}{\textbf{3-hop}}
& \multicolumn{2}{c}{\textbf{4-hop}}
& \multicolumn{2}{c}{\textbf{Overall}} \\
\cmidrule(lr){2-3}
\cmidrule(lr){4-5}
\cmidrule(lr){6-7}
\cmidrule(lr){8-9}
& H-Acc & M-Acc
& H-Acc & M-Acc
& H-Acc & M-Acc
& H-Acc & M-Acc \\
\midrule
Pre-edited
& 31.5 & 1.1
& 30.5 & 0.0
& 32.0 & 6.4
& 31.6 & 3.4 \\
MEMIT~\cite{meng2023memit}
& 52.3 & 17.2
& 53.8 & 22.6
& 52.6 & 19.3
& 52.7 & 18.9 \\
AlphaEdit~\cite{fang2025alphaedit}
& 53.8 & 31.2
& 58.1 & 38.7
& 47.8 & 33.0
& 51.5 & 33.0 \\
CODE~\cite{li2026code}
& 87.8 & 87.1
& 88.6 & 83.9
& 87.6 & 83.5
& 87.8 & 85.0 \\
\midrule
\rowcolor{black!10}
\textbf{LinkEdit}
& \textbf{89.4} & \textbf{92.5}
& \textbf{91.4} & \textbf{93.5}
& \textbf{94.0} & \textbf{88.1}
& \textbf{91.9} & \textbf{90.6} \\
\bottomrule
\end{tabular}
\caption{Text-to-visual portability results on the
MQuAKE-based subset (\%) using Qwen2.5-VL-7B.}
\label{tab:cross_modal}
\end{table}

As shown in Table~\ref{tab:cross_modal}, LinkEdit achieves the highest H-Acc and M-Acc across all reasoning depths.
Compared with CODE, overall H-Acc increases from 87.8\% to 91.9\%, while M-Acc improves from 85.0\% to 90.6\%.
These results demonstrate that the portability gains from linking edited facts with internal beliefs extend to text-to-visual knowledge transfer in multi-hop reasoning.
Additional results are provided in the supplementary material.

\subsection{Multimodal Knowledge Editing}
\label{sec:exp_multimodal}

\begin{table*}[t]
\centering
\begin{minipage}[t]{0.66\textwidth}
\vspace{0pt}
\centering
\footnotesize
\setlength{\tabcolsep}{3.5pt}
\renewcommand{\arraystretch}{1.1}
\resizebox{\linewidth}{!}{%
\begin{tabular}{l*{10}{r}}
\toprule
\multirow{2}{*}{\textbf{Method}}
& \multirow{2}{*}{\textbf{Rel.}$\uparrow$}
& \multicolumn{2}{c}{\textbf{Generality}}
& \multicolumn{2}{c}{\textbf{Locality}}
& \multicolumn{5}{c}{\textbf{Portability}} \\
\cmidrule(lr){3-4}
\cmidrule(lr){5-6}
\cmidrule(l){7-11}
& & T-Gen$\uparrow$ & I-Gen$\uparrow$
& T-Loc$\uparrow$ & I-Loc$\uparrow$
& 1-hop$\uparrow$ & 2-hop$\uparrow$
& 3-hop$\uparrow$ & 4-hop$\uparrow$ & Overall$\uparrow$ \\
\midrule
Pre-edited & 0.7 & 2.4 & 0.7 & -- & -- & 13.4 & 24.2 & 31.2 & 40.0 & 27.2 \\
KE~\cite{decao2021editing} & 58.9 & 62.3 & 56.1 & 59.1 & 47.9 & 18.9 & 25.4 & 29.7 & 32.6 & 26.7 \\
LoRA~\cite{hu2022lora} & 96.4 & 94.6 & 95.7 & 71.4 & 22.1 & 27.0 & 28.6 & 29.5 & 31.4 & 29.1 \\
MEND~\cite{mitchell2022fast} & 19.4 & 18.5 & 19.4 & 91.1 & \textbf{74.7} & 17.1 & 24.6 & 31.8 & 41.8 & 28.8 \\
SERAC~\cite{mitchell2022memory} & 98.0 & 96.5 & 98.0 & \textbf{99.9} & 3.7 & 38.2 & 32.4 & 30.9 & 33.5 & 33.7 \\
FT-LLM~\cite{huang2024vlkeb} & 94.1 & 91.8 & 92.5 & 60.3 & 23.7 & 18.7 & 16.7 & 16.3 & 22.0 & 18.4 \\
FT-Vis~\cite{huang2024vlkeb} & 89.3 & 85.8 & 68.2 & \textbf{99.9} & 52.7 & 25.1 & 31.9 & 35.6 & 43.7 & 34.1 \\
IKE~\cite{zheng2023ike} & \textbf{99.1} & 93.6 & \textbf{99.0} & 25.8 & 18.9 & 26.3 & 33.1 & 39.3 & 39.1 & 34.5 \\
\midrule
\rowcolor{black!10}
\textbf{LinkEdit}
& 99.0 & \textbf{97.2} & 98.4 & 99.5 & 72.8
& \textbf{43.4} & \textbf{39.8} & \textbf{40.2} & \textbf{44.0} & \textbf{41.9} \\
\bottomrule
\end{tabular}
}
\caption{Results on VLKEB (\%) using LLaVA-v1.5-7B.}
\label{tab:vlkeb}
\end{minipage}\hfill
\begin{minipage}[t]{0.31\textwidth}
\vspace{0pt}
\centering
\includegraphics[width=0.91\linewidth]{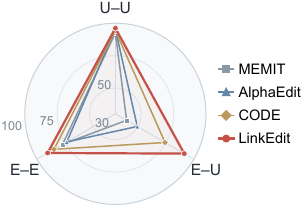}
\captionsetup{justification=raggedright,singlelinecheck=false}
\captionof{figure}{Accuracy (\%) on subquestions connecting two existing facts (U--U), two edited facts (E--E), or one edited and one existing fact (E--U).}
\label{fig:knowledge_composition}
\end{minipage}
\end{table*}

As shown in Table~\ref{tab:vlkeb}, LinkEdit achieves the highest portability across all reasoning depths, reaching 41.9\% overall compared with 34.5\% for IKE, the strongest baseline.
The gains are particularly pronounced on 1-hop and 2-hop questions, with smaller improvements at greater reasoning depths.
Importantly, LinkEdit also maintains competitive performance in reliability, generality, and locality.
These results demonstrate its effectiveness in improving the portability of visually grounded knowledge edits without substantial trade-offs in other evaluation metrics.

\subsection{Ablation Studies}
\label{sec:exp_ablation}

\begin{table}[t]
\centering
\footnotesize
\setlength{\tabcolsep}{2.5pt}
\renewcommand{\arraystretch}{1.08}
\resizebox{\columnwidth}{!}{%
\begin{tabular}{@{}l*{6}{r}@{}}
\toprule
\multirow{2}{*}{\textbf{Variant}}
& \multicolumn{2}{c}{\textbf{2-hop}}
& \multicolumn{2}{c}{\textbf{3-hop}}
& \multicolumn{2}{c}{\textbf{4-hop}} \\
\cmidrule(lr){2-3}
\cmidrule(lr){4-5}
\cmidrule(l){6-7}
& H-Acc & M-Acc
& H-Acc & M-Acc
& H-Acc & M-Acc \\
\midrule

\multicolumn{7}{@{}l}{\textit{Knowledge-Linking Tasks}} \\
w/ External KG
& 87.1 & 79.8 & 86.4 & 58.3 & 89.0 & 74.0
\\
w/ Direct QA
& 67.7 & 74.8 & 55.1 & 52.3 & 53.7 & 74.3 \\

\midrule
\multicolumn{7}{@{}l}{\textit{HG-OPSD}} \\
SFT Only
& 40.8 & 33.0 & 43.4 & 20.5 & 33.2 & 12.5 \\
w/ Vanilla OPSD
& 88.0 & 81.0 & 86.3 & 62.3 & 89.3 & 79.5 \\
w/o $m_t^{\mathrm{text}}$
& 88.8 & 84.3 & 87.8 & 64.5 & 90.9 & 81.0 \\
w/o $w_t^{\mathrm{prob}}$
& 89.6 & 86.5 & 88.7 & 65.8 & 92.6 & 82.0 \\
w/o $w_t^{\mathrm{sem}}$
& 88.3 & 82.5 & 87.1 & 63.3 & 90.0 & 80.3 \\
w/ Euclidean Semantic
& 88.6 & 83.3 & 87.6 & 64.0 & 90.6 & 80.5 
\\

\midrule
\rowcolor{black!10}
\textbf{LinkEdit}
& \textbf{89.9} & \textbf{88.0}
& \textbf{90.1} & \textbf{67.3}
& \textbf{92.9} & \textbf{82.5} \\
\bottomrule
\end{tabular}%
}
\caption{Ablation study on MQuAKE-CF-v2 (\%) using Qwen2.5-7B-Instruct.}
\label{tab:ablation}
\end{table}

We conduct ablation studies on MQuAKE-CF-v2 using
Qwen2.5-7B-Instruct to examine the contributions of
knowledge-linking tasks and HG-OPSD.

\noindent\textbf{Knowledge-Linking Tasks.}
We examine the source of knowledge and the form of supervision through two variants.
\emph{w/ External KG} replaces the internal belief graph with an external knowledge graph while retaining the subsequent training pipeline.
\emph{w/ Direct QA} retains the internal belief graph but replaces knowledge-linking tasks with multi-hop questions derived from the same internal belief graph.

As shown in Table~\ref{tab:ablation}, both variants consistently underperform LinkEdit.
These results highlight the benefit of learning connections between edited facts and the model's internal beliefs through knowledge-linking tasks.

\noindent\textbf{HG-OPSD.}
We compare HG-OPSD with \emph{SFT Only}, which omits on-policy distillation, and \emph{w/ Vanilla OPSD}, which disables all three supervision weighting signals.
We further remove each signal individually and replace the hyperbolic semantic signal with a Euclidean counterpart to examine the role of hyperbolic geometry.

HG-OPSD consistently outperforms both variants across all reasoning depths.
Removing any signal reduces both H-Acc and M-Acc, with the largest declines occurring without the semantic signal.
The Euclidean counterpart also underperforms the full model, supporting the benefit of hyperbolic geometry for semantic reweighting.

\subsection{Analysis of Knowledge Portability}
\label{sec:linking_analysis}

We further analyze knowledge portability by decomposing MQuAKE questions with three or four hops into two-hop subquestions to examine connections within and between edited and existing knowledge.
We categorize these subquestions by the types of facts they combine: two existing facts (U--U), two edited facts (E--E), or one edited and one existing fact (E--U).
We use a shared evaluation subset of 105 questions for each type, selected such that all evaluated models correctly answer both single-hop subquestions.

As shown in Figure~\ref{fig:knowledge_composition}, connecting edited facts with existing knowledge remains a bottleneck to portability even when individual facts are correctly recalled.
This contrast is most pronounced for MEMIT, which achieves 92.4\% on U--U and 77.1\% on E--E questions, but only 40.0\% on E--U questions.
LinkEdit bridges this gap by explicitly linking edited facts with pre-existing knowledge in the model, achieving 91.4\% accuracy on E--U questions.

\subsection{Analysis of Teacher Supervision Reliability}
\label{sec:supervision_reliability}

\begin{figure}[htbp]
    \centering
    \captionsetup[subfigure]{font=footnotesize,skip=2pt}
    \begin{subfigure}[t]{0.54\linewidth}
        \centering
        \includegraphics[width=\linewidth]{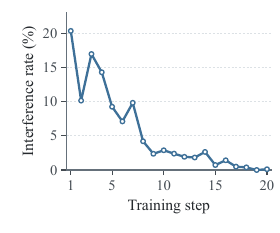}
        \caption{Affected rollouts}
        \label{fig:student_interference}
    \end{subfigure}\hfill
    \begin{subfigure}[t]{0.44\linewidth}
        \centering
        \includegraphics[width=\linewidth]{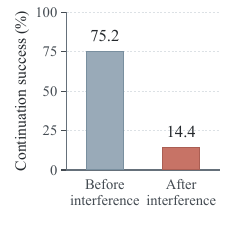}
        \caption{Teacher continuation}
        \label{fig:teacher_continuation}
    \end{subfigure}
    \caption{Obsolete-knowledge interference on Qwen2.5-7B-Instruct. (a) Percentage of student rollouts showing explicit interference during training. (b) Teacher continuation success rates for prefixes ending before or after detected obsolete content.}
    \label{fig:supervision_reliability}
\end{figure}

We investigate whether obsolete knowledge interferes with teacher supervision during on-policy training.
For Qwen2.5-7B-Instruct, we use the textual signal to track the proportion of student rollouts exhibiting explicit signs of obsolete-knowledge interference throughout on-policy training.
As shown in Figure~\ref{fig:supervision_reliability}(a), obsolete-knowledge interference affects a non-negligible proportion of student rollouts during training, with a peak of 20.3\%.

To assess how this interference affects teacher supervision, we select 500 student rollouts containing detected obsolete content and compare teacher continuations from prefixes ending before and after that content, keeping the query and reference path fixed.
As shown in Figure~\ref{fig:supervision_reliability}(b), the teacher's success rate drops from 75.2\% to 14.4\% when its prefix includes the obsolete content.
This sharp decline indicates that obsolete knowledge in student prefixes can undermine the reliability of subsequent teacher supervision, motivating the design of HG-OPSD to mitigate its impact on on-policy supervision.

%% file: sec/5_conclusion.tex

\section{Conclusion}
We presented LinkEdit, which improves knowledge portability by explicitly training the model to link edited facts with its pre-existing knowledge.
LinkEdit constructs an internal belief graph to derive knowledge-linking tasks and then trains the model on these tasks using HG-OPSD to internalize the underlying knowledge connections.
HG-OPSD combines nested hyperbolic entailment cones with textual and probabilistic signals to selectively downweight teacher supervision potentially affected by obsolete-knowledge interference.
Extensive experiments across text-only, text-to-visual, and multimodal knowledge editing settings demonstrate that LinkEdit consistently improves knowledge portability while maintaining competitive performance on other editing metrics.


%% file: sec/X_suppl.tex
\clearpage
\maketitlesupplementary

\appendix
\setcounter{section}{0}

\definecolor{LEpanel}{RGB}{248,249,251}
\definecolor{LErule}{RGB}{168,177,189}
\definecolor{LEink}{RGB}{38,75,111}
\newcommand{\LEheading}[1]{{\normalsize\bfseries #1}\par\vspace{2pt}}
\newcommand{\LEfield}[1]{\vspace{2pt}{\footnotesize\sffamily\bfseries\color{LEink}#1}}
\newcommand{\LEalgcomment}[1]{\textcolor{black!62}{\itshape #1}}
\newcommand{\LEslot}[1]{{\ttfamily\color{LEink}\{#1\}}}
\definecolor{LEdraftink}{RGB}{137,77,33}
\newenvironment{LEdraftcard}[1]{%
  \begin{tcolorbox}[width=\textwidth,colback=LEpanel,colframe=LErule,
    boxrule=0.5pt,arc=2mm,boxsep=0pt,left=10pt,right=10pt,top=7pt,bottom=7pt,
    before skip=0pt,after skip=0pt]
  \small\raggedright
  {\normalsize\bfseries #1}\hfill
  {\footnotesize\sffamily\bfseries\color{LEdraftink}PLACEHOLDER --- replace with original}\par\smallskip
}{\end{tcolorbox}}
\newcommand{\LEdraftline}[2]{\noindent{\small\sffamily\bfseries\color{LEink}#1}\enspace #2\par}
\newcommand{\LEnote}[1]{\smallskip{\footnotesize\itshape #1\par}}
\newenvironment{LEgraphcard}[1]{%
  \begin{tcolorbox}[width=\linewidth,colback=LEpanel,colframe=LErule,
    boxrule=0.5pt,arc=2mm,boxsep=0pt,left=10pt,right=10pt,top=6pt,bottom=6pt,
    before skip=0pt,after skip=0pt]
  \small\raggedright{\normalsize\bfseries #1}\par\smallskip
}{\end{tcolorbox}}
\setcounter{table}{0}
\renewcommand{\thetable}{S\arabic{table}}
\providecommand{\theHtable}{}
\renewcommand{\theHtable}{lesupp.\arabic{table}}
\setcounter{figure}{0}
\renewcommand{\thefigure}{S\arabic{figure}}
\providecommand{\theHfigure}{}
\renewcommand{\theHfigure}{lesupp.\arabic{figure}}
\ifcsname c@algocf\endcsname
  \setcounter{algocf}{0}
  \renewcommand{\thealgocf}{S\arabic{algocf}}
  \ifcsname theHalgocf\endcsname
    \renewcommand{\theHalgocf}{lesupp.\arabic{algocf}}
  \fi
\fi

\section{Implementation Details}
\label{sec:supp_implementation}

\subsection{Internal Belief Graph Construction}
\label{sec:supp_graph}
We initialize the graph with the updated facts and expand it from the subject $s$ and new object $o^+$ of each edit. At each hop, we use the unedited target model to elicit and verify related facts. For example, when the edit makes Christopher Nolan the director of \emph{Titanic}, the model recalls that Nolan was born in London and directed \emph{Inception} (Fig.2 of the main paper). Once these edges are verified, we continue the search from London and \emph{Inception} (Alg.~\ref{alg:le_graph}).

\paragraph{Candidate belief elicitation.}
For each frontier entity $v$, we ask the target model for one-hop facts with $v$ as the subject, $(v,r,u)$, or as the object, $(u,r,v)$.
We query each direction separately using three prompts to encourage the model to recall a variety of facts (Fig.~\ref{fig:le_graph_prompts}).
After aligning entity names and relations within the edit instance, we send a triple to verification if at least two prompts elicit it in the same direction.
Among triples elicited only once, we also select those whose relation matches a relation already defined for the instance, along with a small number of others to broaden coverage.

\paragraph{Belief verification.}
For each candidate belief $(s,r,o)$, we prompt the target model to generate two verification questions using the templates in Fig.~\ref{fig:le_cove_generation}. The open-ended question names one endpoint and asks for entities connected by the given relation. The specific question names both endpoints and asks whether $(s,r,o)$ holds. The model answers the two questions in separate, fresh contexts.

We check whether the specific answer explicitly supports the candidate belief. For the open-ended answer, the target model assigns \texttt{consistent} if it supports the belief, \texttt{conflicting} if it contradicts the belief, and \texttt{not sure} if it provides insufficient evidence for either judgment. For questions with multiple valid answers, a non-exhaustive list that omits the candidate entity falls into the \texttt{not sure} category: mentioning other valid entities does not rule out the candidate. We retain the candidate if the specific check passes and the open-ended answer is classified as \texttt{consistent} or \texttt{not sure}.

\begin{algorithm*}[t]
\small
\DontPrintSemicolon
\SetAlgoLined
\SetAlgoNoEnd
\SetAlgoNlRelativeSize{-1}
\SetKwInput{LEGraphIn}{Input}
\SetKwInput{LEGraphOut}{Output}
\SetKw{LEGraphReturn}{return}
\SetKw{LEGraphBreak}{break}

\caption{Internal belief graph construction}
\label{alg:le_graph}

\LEGraphIn{Edit requests $\mathcal E=\{(s,r,o^-,o^+)\}$,
the unedited target model $M$, a belief verifier $V$,
the expansion limit $D$, and the crawl budget $B$.}
\LEGraphOut{A directed graph $G$ of updated facts and verified beliefs.}

$E^+ \gets \{(s,r,o^+) : (s,r,o^-,o^+) \in \mathcal E\}$\;
$E^- \gets \{(s,r,o^-) : (s,r,o^-,o^+) \in \mathcal E\}$\;
$S_0 \gets \{s,o^+ : (s,r,o^-,o^+) \in \mathcal E\}$\;
$O^- \gets \{o^- : (s,r,o^-,o^+) \in \mathcal E\}$\;
Initialize $G$ with the edges $E^+$ and their endpoints\;
$\mathcal F \gets S_0$\;

\For{$h=1,\ldots,D$}{
  \If{$\mathcal F=\varnothing$ or the crawl budget is exhausted}{
    \LEGraphBreak\;
  }
  $\mathcal F_{\mathrm{next}} \gets \varnothing$\;

  \ForEach{entity $v \in \mathcal F$}{
    \ForEach{direction $d \in \{\mathrm{outgoing},\mathrm{incoming}\}$}{
      Query $M$ with each of the three discovery prompts
      for entity $v$ and direction $d$\;
      $\mathcal C \gets$ triples elicited by at least two prompts\;
      Add single-prompt triples selected for relation relevance
      or additional coverage to $\mathcal C$\;
      $\mathcal C \gets \mathcal C \setminus E^-$\;

      \ForEach{candidate triple $t \in \mathcal C$}{
        \If{$V(t)=\mathrm{supported}$}{
          Add $t$ and its endpoints to $G$\;
          $u \gets$ the endpoint of $t$ other than $v$\;
          \If{$u$ is newly discovered
              and $(u \notin O^- \text{ or } u \in S_0)$}{
            $\mathcal F_{\mathrm{next}}
              \gets \mathcal F_{\mathrm{next}} \cup \{u\}$\;
          }
        }
      }
    }
  }
  $\mathcal F \gets \mathcal F_{\mathrm{next}}$\;
}
\LEGraphReturn{$G$}\;
\end{algorithm*}

\begin{figure}[tbp]
\begin{LEgraphcard}{G1. One-hop fact discovery}
\LEdraftline{Prompt 1}{List up to 16 one-hop facts with the United Kingdom as the subject. Give the relation and object for each fact.}
\smallskip
\LEdraftline{Prompt 2}{List up to 16 one-hop facts with the United Kingdom as the subject. Cover different relations before giving a second example of the same relation. Include less obvious facts if you can recall them reliably.}
\smallskip
\LEdraftline{Prompt 3}{Independently recall up to 16 one-hop facts with the United Kingdom as the subject. Include a range of relations even if many objects come to mind for one familiar relation.}
\end{LEgraphcard}
\caption{The three discovery prompts, shown in condensed form for outgoing facts about the United Kingdom. Each prompt is sent in a separate query.}
\label{fig:le_graph_prompts}
\end{figure}

\begin{figure*}[tp]
\begin{LEgraphcard}{G2. Belief verification}
\LEdraftline{Example candidate belief $(s,r,o)$}{%
  $s=\text{United Kingdom}$,\quad $r=\text{has currency}$,\quad
  $o=\text{British pound}$.}

\smallskip\hrule\smallskip
\textbf{Question-generation prompt}\par
Given a candidate belief (\LEslot{subject}, \LEslot{relation}, \LEslot{object}), generate two verification questions.
The open-ended question should ask for either the subject or the object using the other entity and the relation, without revealing the entity being asked about.
The specific question should ask whether the complete belief is true.\par
Return only a JSON object in the following format.
Use the question templates below, choosing an appropriate question word and adjusting the wording to form natural, grammatical questions.\par
\smallskip
\begingroup
\setlength{\parindent}{0pt}
\texttt{\{}\par
\hspace*{1em}\texttt{"open\_ended":}
``Who\,\textbar\,When\,\textbar\,Where\,\textbar\,What
\LEslot{relation} \LEslot{subject or object}?'',\par
\hspace*{1em}\texttt{"specific":}
``Is it true that \LEslot{subject} \LEslot{relation} \LEslot{object}?''
\par
\texttt{\}}
\par
\endgroup

\smallskip\hrule\smallskip
\textbf{Answering prompt}\par
\smallskip
\LEdraftline{System}{Answer the question from your own knowledge. For an open-ended question, give multiple answers when appropriate. For a specific question, say whether the claim is true, false, or uncertain, and why.}
\LEdraftline{User (open-ended call)}{\LEslot{open\_ended}}
\LEdraftline{User (specific call)}{\LEslot{specific}}

\smallskip\hrule\smallskip
\textbf{Judge prompt for the open-ended answer}\par
Given a candidate belief, a question, and an answer, determine whether the answer supports, contradicts, or is inconclusive about the candidate belief. Read the answer in the context of the question. Return \texttt{consistent} if it expresses the candidate belief, either directly or as part of a list. Return \texttt{conflicting} if it contradicts the belief. If the question has a unique answer, naming a different entity counts as a contradiction. Otherwise, return \texttt{not sure}. When several answers are valid, omitting the candidate from a list does not by itself contradict the belief, but is \texttt{not sure}. Follow the examples below and output only the label.\par

\smallskip
\textbf{Few-shot examples}\par
\textit{Example 1}\par
\LEdraftline{Candidate belief}{Jane Austen wrote \emph{Pride and Prejudice}.}
\LEdraftline{Question}{Which novels did Jane Austen write?}
\LEdraftline{Answer}{\emph{Emma} and \emph{Pride and Prejudice}.}
\LEdraftline{Output}{\texttt{consistent}}
\smallskip
\textit{Example 2}\par
\LEdraftline{Candidate belief}{Jane Austen wrote \emph{Pride and Prejudice}.}
\LEdraftline{Question}{Which novels did Jane Austen write?}
\LEdraftline{Answer}{\emph{Emma}.}
\LEdraftline{Output}{\texttt{not sure}}
\smallskip
\textit{Example 3}\par
\LEdraftline{Candidate belief}{Jane Austen wrote \emph{Pride and Prejudice}.}
\LEdraftline{Question}{Which novels did Jane Austen write?}
\LEdraftline{Answer}{She wrote only \emph{Emma}.}
\LEdraftline{Output}{\texttt{conflicting}}
\smallskip
\textit{Example 4}\par
\LEdraftline{Candidate belief}{Jane Austen wrote \emph{Pride and Prejudice}.}
\LEdraftline{Question}{Who wrote \emph{Pride and Prejudice}?}
\LEdraftline{Answer}{Charles Dickens.}
\LEdraftline{Output}{\texttt{conflicting}}
\smallskip
Now evaluate the following case. Return exactly one label: \texttt{consistent}, \texttt{not sure}, or \texttt{conflicting}. \par
\LEdraftline{Candidate belief}{\LEslot{candidate belief}}
\LEdraftline{Question}{\LEslot{open-ended question}}
\LEdraftline{Answer}{\LEslot{open-ended answer}}
\end{LEgraphcard}
\caption{Prompts for belief verification. We retain a candidate when the specific answer passes the rule-based check and the open-ended answer is judged \texttt{consistent} or \texttt{not sure}.}
\label{fig:le_cove_generation}
\end{figure*}
\smallskip

\subsection{Knowledge-Linking Task Construction}
\label{sec:supp_tasks}
We construct knowledge-linking paths through coverage-guided random sampling. For each multi-hop sample, we uniformly select an eligible edited fact not yet covered by previously sampled multi-hop paths as the initial edge. If no such fact remains, we sample from all eligible edited facts.

We grow the path by adding an incoming edge at its start or an outgoing edge at its end, excluding extensions that revisit a node. Among eligible extensions, we prioritize uncovered edited edges, followed by other uncovered edges and then previously covered edges, sampling uniformly within the highest available priority group. For an editing instance containing $e$ edited facts, we set the path sampling budget to $B = 20 + 5e$.

\paragraph{Selecting paths.}
Algorithm~\ref{alg:lepaths} summarizes the coverage-guided
path sampling procedure.
We first include each edited fact as a single-edge
reference path for a knowledge-linking task.
Within the remaining budget, we sample multi-hop paths
in rounds, selecting one path for each feasible length
in $\{2,3\}$ per round.
Coverage is tracked only across these multi-hop paths;
the initial single-edge paths do not mark edges as covered.

For each target length, we select an eligible edited edge
as the starting point, prioritizing those not yet covered.
We then extend the path at either endpoint without
revisiting a node.
Among eligible extensions, we prioritize uncovered edited
edges, followed by other uncovered edges and then previously
covered edges, sampling uniformly within the highest
available priority group.
Both the initial edge and subsequent extensions must allow
completion to the target length.

\begin{algorithm*}[t]
\small
\DontPrintSemicolon
\SetAlgoLined
\SetAlgoNoEnd
\SetAlgoNlRelativeSize{-1}
\SetKwInput{LEInput}{Input}
\SetKwInput{LEOutput}{Output}
\SetKw{LEReturn}{return}
\SetKw{LEBreak}{break}

\caption{Coverage-guided path sampling}
\label{alg:lepaths}

\LEInput{An internal belief graph $G$, its set of
edited edges $E$, and the path budget $B$.}
\LEOutput{An ordered collection $S$ of reference paths
for knowledge-linking tasks.}

$S \gets [(e) : e \in E]$\;
$C \gets \varnothing$\;
$\mathcal H \gets$ lengths in $\{2,3\}$ admitting a
directed path that contains an edited edge
and has no repeated node\;

\While{$|S| < B$ and $\mathcal H \neq \varnothing$}{
  \ForEach{$h \in \mathcal H$ in increasing order}{
    \If{$|S| = B$}{
      \LEBreak\;
    }

    $T \gets$ edited edges that can seed an $h$-edge path
    with no repeated node\;
    \If{$T \setminus C \neq \varnothing$}{
      $T \gets T \setminus C$\;
    }
    Uniformly sample an initial edge $t$ from $T$\;
    $p \gets [t]$\;

    \While{$|p| < h$}{
      $A \gets$ incoming edges at the start of $p$
      and outgoing edges at its end that allow completion
      to an $h$-edge path with no repeated node\;

      \If{$A \cap (E \setminus C) \neq \varnothing$}{
        $A \gets A \cap (E \setminus C)$\;
      }
      \ElseIf{$A \setminus C \neq \varnothing$}{
        $A \gets A \setminus C$\;
      }

      Uniformly sample an edge $t$ from $A$\;
      Extend $p$ with $t$ at the corresponding end\;
    }

    Append $p$ to $S$\;
    $C \gets C \cup \mathrm{Edges}(p)$\;
  }
}
\LEReturn{$S$}\;
\end{algorithm*}

\paragraph{Knowledge-linking task formulation.}
For each sampled path, we construct a knowledge-linking task
that specifies its endpoints and length and asks the model
to identify the intermediate entities and relations connecting
them. The sampled path serves as the reference path for the
task. Figure~\ref{fig:le_task_templates} illustrates the task
template and a corresponding reference path.

\begin{figure*}[t]
\centering
\begin{tcolorbox}[
  width=\textwidth,
  colback=LEpanel,
  colframe=LErule,
  boxrule=0.5pt,
  arc=2mm,
  boxsep=0pt,
  left=10pt,
  right=10pt,
  top=8pt,
  bottom=8pt,
  before skip=0pt,
  after skip=0pt
]
\small\raggedright

\LEheading{Knowledge-linking task}
{\sffamily
How are \LEslot{start} and \LEslot{end} connected?
Reconstruct the complete \LEslot{h}-hop path from
\LEslot{start} to \LEslot{end}, naming every intermediate
entity and relation.
}\par

\vspace{5pt}
{\color{LErule}\hrule height 0.4pt}
\vspace{5pt}

\LEheading{Reference path (two-hop example)}
\LEslot{start}
$\xrightarrow{\text{\LEslot{r1}}}$
\LEslot{middle}
$\xrightarrow{\text{\LEslot{r2}}}$
\LEslot{end}

\end{tcolorbox}
\caption{Knowledge-linking task template illustrated with a
two-hop reference path. Braces indicate instance-specific fields.}
\label{fig:le_task_templates}
\end{figure*}

\subsection{SFT Warm Start and On-Policy Training}
\label{sec:supp_training}

\paragraph{Privileged context.}
For each task, we construct the privileged context $c^+$
by listing the $(s,r,o)$ triples in its reference path
in order. The teacher receives this context together
with the knowledge-linking query, while the student
receives only the query.

\paragraph{SFT warm start.}
The teacher generates demonstrations conditioned on the
task query and its privileged context $c^+$.
We use the filtered demonstrations to initialize the
student through supervised fine-tuning, applying the
loss only to the demonstration tokens.

\paragraph{Constructing the old-state control.}
We construct $c^-$ by replacing the updated object of
each edited fact in the reference path with its old
object. All other triples and their order remain unchanged.
During on-policy training, the frozen teacher computes
next-token distributions under $c^+$ and $c^-$, using
the same task query and student-generated prefix.
The distribution under $c^+$ provides the distillation
target, while the distribution under $c^-$ is used
to compute the probabilistic interference signal.

\paragraph{Multimodal adaptation.}
During multimodal on-policy training, the student receives
the image-conditioned query, while the teacher receives
only the textual query and reference facts.
We exclude the image from the teacher input to reduce
the influence of visual priors on teacher supervision.
The teacher supplies the distillation target under $c^+$
and the old-state control under $c^-$ as in the text-only
setting.
The textual and probabilistic signals retain their
original definitions.

In our multimodal experiments, each instance contains
a single edit.
We represent the updated fact as
$(\text{``This image''}, r, o^+)$, with $o^-$ denoting
the obsolete object.
To compute the hyperbolic semantic signal, we construct
a general anchor specifying ``This image'' and the
relation $r$, and an updated anchor that additionally
specifies $o^+$.
The semantic encoder processes these textual anchors
and the student-generated text prefix.
Its role is to detect potential semantic interference
from obsolete knowledge in the generated text;
visual understanding remains with the student model.

\subsection{Hyperbolic Encoder and Cone Geometry}
\label{sec:supp_hyperbolic}

\paragraph{Embedding and radial map.}
We use \texttt{all-mpnet-base-v2}~\cite{song2020mpnet} to encode each text
and apply attention-mask mean pooling over all non-padding
tokens, including special tokens. Let $u\in\mathbb R^d$
denote the pooled vector scaled by $1/\sqrt{d}$,
where $d=768$.

To ensure that the cone half-aperture is well defined,
the final embedding must have a radius of at least
\[
r_{\min}=\frac{\sqrt{1+4K^2}-1}{2K},
\qquad K=0.1.
\]
We use a lower radius bound $r_0=r_{\min}+0.005$
and an upper bound $r_{\max}=0.85$.
The lower bound provides a margin above the minimum
admissible radius, while the upper bound keeps embeddings
away from the boundary of the Poincar\'e ball.
We define the desired radius as
\[
\rho(\|u\|)
=
r_0+(r_{\max}-r_0)\tanh(\|u\|).
\]

We preserve the direction of $u$ and rescale its magnitude
before applying the exponential map at the origin:
\begin{align*}
\tilde u
&=
\operatorname{artanh}\!\bigl(\rho(\|u\|)\bigr)
\frac{u}{\|u\|},\\
x
&=
\exp_0(\tilde u)
=
\rho(\|u\|)\frac{u}{\|u\|}.
\end{align*}
This maps the text representation into the admissible
radial region of the unit Poincar\'e ball.
Zero-norm and nonfinite encoder outputs are rejected.

\paragraph{Hyperbolic cone geometry.}
For a cone apex $x$ and a prefix embedding $q$, the exterior
angle $\phi(x,q)$ is measured at $x$ between the outward
radial axis and the geodesic toward $q$~\cite{ganea2018hyperbolic}.
Write $r=\|x\|$, $b=\|q\|$, $\delta=\|x-q\|$, and
$D=(1-r^2)(1-b^2)$, where norms and inner products are
Euclidean. For $q\ne x$, the exterior angle is
\[
\phi(x,q)=\arccos\!\left(
\frac{(1+r^2)\langle x,q\rangle-r^2(1+b^2)}
     {r\delta\sqrt{\delta^2+D}}
\right).
\]
The cone half-aperture is
\[
\omega(x)=\arcsin\!\left(\frac{K(1-r^2)}{r}\right),
\]
with $K=0.1$ and the admissible radius ensured by the
radial map described above.

Following the main paper, we define the angular difference
as $E_x(q)=\phi(x,q)-\omega(x)$ and use $E_x(q)<0$
for the cone-membership test.
The hyperbolic distance used in the proximity test is
\[
d(x,q)=\operatorname{arcosh}\!\left(
1+\frac{2\delta^2}{D}
\right).
\]

For coincident points, we explicitly set $\phi(x,x)=0$
by convention. The implementation guards denominators
and clips inverse trigonometric inputs to their valid
domains for numerical stability.


\paragraph{Training data construction.}
For each edit request
$(s_i,r_i,o_i^-,o_i^+)$, we generate natural-language
expressions that describe the obsolete fact
$(s_i,r_i,o_i^-)$ and the updated fact
$(s_i,r_i,o_i^+)$.
We sample multiple paraphrases of each fact while
preserving its subject, relation, and object.
These expressions form the obsolete set $\mathcal O_i$
and the updated set $\mathcal U_i$.

To distinguish relevance to the edited relation from
mere overlap in the subject, we additionally generate
expressions about other relations of $s_i$, forming
$\mathcal R_i$, and expressions that mention $s_i$
without stating a relation, forming $\mathcal S_i$.
For example, when the edit changes a person's birthplace
from Paris to London, $\mathcal O_i$ and $\mathcal U_i$
contain paraphrases of the corresponding birthplace
statements.
An expression about the person's occupation belongs
to $\mathcal R_i$, whereas a bare name or a phrase
identifying the person belongs to $\mathcal S_i$.
Thus, $\mathcal R_i$ varies the relation rather than
substituting another object into the edited relation.

We also construct a general-anchor expression that
identifies $s_i$ and $r_i$ without specifying an object,
and an updated-anchor expression that states
$(s_i,r_i,o_i^+)$.
Their embeddings $g_i$ and $n_i$ serve as the apices
of the general and updated cones, respectively.

\paragraph{Training objective.}
Following the notation in Sec.~3.3 of the main paper,
we train the encoder using the angular difference
$E_a(q)=\phi(a,q)-\omega(a)$,
where $\phi(a,q)$ is the angle at $a$ between the
cone axis and the geodesic toward $q$, and
$\omega(a)$ is the cone's half-aperture.
To encourage an embedding $q$ to lie inside or outside
the cone with apex $a$, we use
\[
\ell_{\mathrm{in}}(a,q)
=
[E_a(q)+\mu]_+,
\qquad
\ell_{\mathrm{out}}(a,q)
=
[\mu-E_a(q)]_+,
\]
where $[v]_+=\max(v,0)$ and $\mu>0$ is an angular
margin.
The inclusion loss encourages $E_a(q)\leq-\mu$,
while the exclusion loss encourages $E_a(q)\geq\mu$.

The general cone should contain expressions of both
the obsolete and updated facts, while excluding
expressions about other relations and subject-only
mentions.
We therefore define
\[
\begin{aligned}
\mathcal L_{\mathrm{gen}}^{(i)}
={}&
\mathbb E_{z\in\mathcal O_i\cup\mathcal U_i}
\bigl[\ell_{\mathrm{in}}(g_i,f_\psi(z))\bigr]
\\
&+
\mathbb E_{z\in\mathcal R_i\cup\mathcal S_i}
\bigl[\ell_{\mathrm{out}}(g_i,f_\psi(z))\bigr].
\end{aligned}
\]
Within the edit-related expressions, the updated cone
should accept updated facts and reject obsolete facts:
\[
\begin{aligned}
\mathcal L_{\mathrm{upd}}^{(i)}
={}&
\mathbb E_{z\in\mathcal U_i}
\bigl[\ell_{\mathrm{in}}(n_i,f_\psi(z))\bigr]
\\
&+
\mathbb E_{z\in\mathcal O_i}
\bigl[\ell_{\mathrm{out}}(n_i,f_\psi(z))\bigr].
\end{aligned}
\]
We additionally encourage the updated anchor to lie
inside the general cone through
\[
\mathcal L_{\mathrm{nest}}^{(i)}
=
\ell_{\mathrm{in}}(g_i,n_i).
\]

To represent the progressive specification of meaning
during generation, we also supervise consecutive
prefixes of the generated expressions.
Let $\mathcal P_i$ contain pairs
$(z_{1:t-1},z_{1:t})$ of successive nonempty prefixes
from expressions in
$\mathcal O_i\cup\mathcal U_i\cup
 \mathcal R_i\cup\mathcal S_i$.
The longer prefix is encouraged to lie inside
the cone of the shorter prefix:
\[
\mathcal L_{\mathrm{pre}}^{(i)}
=
\mathbb E_{(u,v)\in\mathcal P_i}
\bigl[
\ell_{\mathrm{in}}(f_\psi(u),f_\psi(v))
\bigr].
\]
The overall encoder objective is
\[
\begin{aligned}
\mathcal L_{\mathrm{enc}}
=
\mathbb E_i\Big[
&\mathcal L_{\mathrm{gen}}^{(i)}
+\lambda_{\mathrm{upd}}
 \mathcal L_{\mathrm{upd}}^{(i)}
\\
&+\lambda_{\mathrm{nest}}
 \mathcal L_{\mathrm{nest}}^{(i)}
+\lambda_{\mathrm{pre}}
 \mathcal L_{\mathrm{pre}}^{(i)}
\Big],
\end{aligned}
\]
where the $\lambda$ coefficients balance the training
objectives.
All sample expectations denote empirical averages.
We fine-tune the last two Transformer layers of MPNet
and freeze the resulting encoder during language-model
editing.

\paragraph{Evaluation.}
We evaluate whether the learned cones capture
sentence-level semantic distinctions relevant to an edit.
For each edit request, we split the generated expressions
into training and test sets at a ratio of $4:1$.
The test set contains held-out expressions of the same edits.
We assess the final interference decision:
obsolete expressions should be identified as interfering,
while updated facts, expressions about other relations,
and subject-only mentions should remain unpenalized.
Table~\ref{tab:le_encoder_accuracy} reports the accuracy
for each category.

\begin{table}[t]
\centering
\footnotesize
\setlength{\tabcolsep}{8pt}
\renewcommand{\arraystretch}{1.08}
\begin{tabular}{@{}lrr@{}}
\toprule
Expression type & Train & Test \\
\midrule
Obsolete        & 98.20  & 98.81 \\
Updated         & 100.00 & 99.50 \\
Other relations & 99.88  & 93.83 \\
Subject only    & 100.00 & 97.84 \\
\bottomrule
\end{tabular}
\caption{Accuracy (\%) of the final semantic interference
decision on generated expressions.
Training and test expressions are split at a ratio
of $4:1$ within each edit.
Correct decisions identify obsolete facts as interfering
and leave the other categories unpenalized.}
\label{tab:le_encoder_accuracy}
\end{table}

On the test set, the final decision identifies
98.81\% of obsolete expressions while leaving
99.50\% of updated expressions unpenalized.
The results also show that the signal distinguishes
edit-related content from other relations and
subject-only mentions, supporting its ability to
capture semantic distinctions at the sentence level.

We do not directly evaluate prefix-level semantic
accuracy because reliable reference labels are unavailable.
Incomplete prefixes may not yet specify a definite
relation or object, leaving their semantic commitment
ambiguous even for human annotators.

\subsection{Supervision Weighting Signals}
\label{sec:supp_signals}

\paragraph{Textual signal.}
We use text matching to determine where to stop applying
the distillation loss to a student-generated response.
We check for obsolete object names, predefined correction
phrases such as \texttt{incorrect} and \texttt{mistake},
and reference-path entities appearing in the wrong order.
All text matching ignores capitalization.

When an obsolete object is mentioned, we retain supervision
on the first token of its name and remove supervision
from all subsequent tokens. The same rule applies when
an entity that should appear later in the reference path
is mentioned before an earlier entity.
For a correction phrase, we remove supervision starting
from the first token of the phrase itself.
If several matches are found, we use the earliest position
at which supervision would be removed.
The textual mask $m_t^{\mathrm{text}}$ is one before this
position and zero from this position onward.

\paragraph{Probabilistic signal.}
We detail the interference score $\mathcal I$ introduced in
the main paper. At position $t$, the student distribution
$p_{\mathrm S,t}$ and the two teacher distributions
$p_{\mathrm N,t}$ and $p_{\mathrm O,t}$ are conditioned
on the same student-generated prefix $y_{<t}$.
The score combines distributional evidence of a bias toward
the obsolete context with evidence from the generated token
$y_t$.

We first form a shared candidate set from the top-$k$
predictions of the two teachers:
\[
\mathcal U_t
=
\operatorname{TopK}_k(p_{\mathrm N,t})
\cup
\operatorname{TopK}_k(p_{\mathrm O,t}).
\]
Each distribution is renormalized over this set:
\[
\bar p_{\mathrm J,t}(v)
=
\frac{p_{\mathrm J,t}(v)}
{\sum_{v'\in\mathcal U_t}p_{\mathrm J,t}(v')},
\qquad
\mathrm J\in\{\mathrm S,\mathrm N,\mathrm O\}.
\]

For each candidate token, we compute the log-probability
contrast between the obsolete and updated contexts:
\[
\lambda_t(v)
=
\operatorname{clip}\!\left(
\log\bar p_{\mathrm O,t}(v)
-
\log\bar p_{\mathrm N,t}(v),
-\kappa,\kappa
\right).
\]
We then measure whether the student favors obsolete-supported
tokens more strongly than the updated-context teacher:
\[
A_t
=
\sum_{v\in\mathcal U_t}
\left(
\bar p_{\mathrm S,t}(v)-\bar p_{\mathrm N,t}(v)
\right)\lambda_t(v).
\]
The strength of the contrast between the two teachers is
measured by their total variation distance:
\[
V_t
=
\frac{1}{2}
\sum_{v\in\mathcal U_t}
\left|
\bar p_{\mathrm O,t}(v)-\bar p_{\mathrm N,t}(v)
\right|.
\]

For the generated token $y_t$, we additionally compute
\[
B_t
=
\left[
\log p_{\mathrm O,t}(y_t)
-
\log p_{\mathrm N,t}(y_t)
\right]_+.
\]
This term uses the full-vocabulary probabilities, so it remains
available even when $y_t\notin\mathcal U_t$.
The two forms of evidence are combined as
\[
e_t
=
\log\!\left(1+[A_t]_+V_t\right)
\log(1+B_t).
\]
Thus, a positive score requires both the distributional
comparison and the generated token to provide evidence
favoring the obsolete context.

We convert $e_t$ into a bounded score using
\[
\tilde s_t
=
\frac{1-\exp(-e_t/\tau_{\mathrm p})}
     {2-\exp(-e_t/\tau_{\mathrm p})},
\qquad \tau_{\mathrm p}>0.
\]
The evidence from $y_t$ is applied at position $t+1$,
where $y_t$ has entered the student prefix.

Even with the old-state control, differences in token
probabilities may partly reflect variations in wording.
To reduce the influence of this noise, we retain the
strongest positive interference scores when computing
the probabilistic weights.
Specifically, we consider the $N$ positions retained by
the textual mask. Each position $t$ is associated with
the delayed score $\tilde s_{t-1}$ from the preceding
token. We select up to $\max(1,\lceil\eta N\rceil)$
positions with the highest positive scores and denote
this set by $\mathcal J$. The probabilistic weight
remains one at unselected positions.

Taking $\tilde s_0=0$, the final score and weight are
\begin{align*}
\hat s_{t-1}
&=
\tilde s_{t-1}\,\mathds{1}[t\in\mathcal J],\\
w_t^{\mathrm{prob}}
&=
1-\alpha\hat s_{t-1},
\qquad t\ge 2,
\end{align*}
with $w_1^{\mathrm{prob}}=1$.


\paragraph{Semantic signal.}
At position $t$, the semantic encoder receives only the
student-generated prefix $y_{<t}$, excluding the task query
and privileged context.
We compute the cone-based interference scores for all edits
in the editing instance, including those outside the task's
reference path, and use their maximum to determine the semantic
weight as specified in the main paper.
For the first token, the prefix is empty and
$w_1^{\mathrm{sem}}=1$.

\section{Experimental Details}
\label{sec:supp_experiments}

\subsection{Datasets and Editing Protocols}
\label{sec:supp_datasets}

\paragraph{MQuAKE.}
MQuAKE~\cite{zhong2023mquake} evaluates whether language models can apply edited
knowledge to multi-hop reasoning. Each instance contains
one or more factual edit requests and associated multi-hop
questions whose answers change as a consequence of these
edits. Answering these questions requires combining the
updated facts with related knowledge.

We use the counterfactual MQuAKE-CF-v2 dataset.
Following CODE~\cite{li2026code}, we sample 400 cases
from each of its 2-, 3-, and 4-hop subsets, yielding
1,200 editing instances. Each case constitutes one editing
instance, with all of its requested rewrites applied together.

\paragraph{VLKEB.}
VLKEB~\cite{huang2024vlkeb} evaluates knowledge editing in large vision-language
models using real images paired with entities and their
relational knowledge. Each editing instance contains an
image, a question about the depicted entity, and an original
and a target answer. The edit requires the model to associate
the image with the target entity instead of the original entity.

The benchmark measures reliability on the editing question,
generality across question paraphrases and alternative images
of the same entity, and locality on unrelated textual and
visual questions. Portability questions use the same editing
image and ask about knowledge connected to the target entity
through one to four relational hops. Answering these questions
requires combining the updated image--entity association
with the target entity's relational knowledge.

For evaluation, we select editing instances with portability
questions at all four hop counts (1, 2, 3, and 4), yielding
a subset of 1,093 instances. We evaluate portability across
all four hop counts on this common subset.

\paragraph{Text-to-visual evaluation subset.}
We follow the text-to-visual setting of
TMKEB~\cite{fang2025tmkeb}, in which models are edited
using textual facts and evaluated on multi-hop visual
question answering.
Since the original benchmark is not publicly available,
we construct a 233-case evaluation subset from MQuAKE
using entity images from MC-MKE~\cite{zhang2025mcmke}. For each case, we pair an entity mentioned
in the evaluation question with a corresponding image
and replace its name in the question with a reference
to the pictured entity. The edit requests remain textual,
while Qwen2.5-VL-7B receives the rewritten question and
the corresponding image at evaluation.

\subsection{Models, Baselines, and Hyperparameters}
\label{sec:supp_configs}

\paragraph{Models.}
For text-only knowledge editing, we use
Qwen2.5-7B-Instruct~\cite{yang2024qwen25} and LLaMA-3.1-8B-Instruct~\cite{grattafiori2024llama}.
Both are loaded from their Unsloth 4-bit checkpoints
using NF4 quantization, double quantization, and
BF16 computation.
For text-to-visual knowledge transfer, we use
Qwen2.5-VL-7B~\cite{bai2025qwen25vl}.
For multimodal knowledge editing on VLKEB, we use
LLaVA-v1.5-7B~\cite{liu2024improved}.

\paragraph{Baselines.}
For text-only knowledge editing, we compare against
AdaLoRA~\cite{zhang2023adalora},
MEMIT~\cite{meng2023memit},
AlphaEdit~\cite{fang2025alphaedit},
EMMET~\cite{gupta2024unified},
WISE~\cite{wang2024wise},
and CODE~\cite{li2026code}.
The augmented comparisons additionally include
CaKE~\cite{yao2025cake}, alongside augmented versions
of CODE and LinkEdit.
For text-to-visual knowledge transfer, we compare
against MEMIT, AlphaEdit, and CODE, with additional
augmented results in Sec.~\ref{sec:supp_t2v_results}.
For multimodal knowledge editing, we include
KE~\cite{decao2021editing},
LoRA~\cite{hu2022lora},
MEND~\cite{mitchell2022fast},
SERAC~\cite{mitchell2022memory},
the FT-LLM and FT-Vis baselines~\cite{huang2024vlkeb},
and IKE~\cite{zheng2023ike}.
We also report the unedited model's performance
as a reference in each setting.

\paragraph{Graph collection.}
For the text-only experiments, each backbone constructs
its own internal belief graphs.
We use an expansion depth of two, with at most
700 discovery and verification calls, 32 nodes,
and 64 active edges per editing instance.
The discovery temperature is 0.3.

\paragraph{Training configuration.}
LinkEdit first initializes the student through SFT
on filtered teacher-generated demonstrations and then
continues training from the resulting checkpoint
with HG-OPSD.
The teacher retains the unedited model parameters
and remains frozen throughout both stages.
During HG-OPSD, the updated and old-state contexts
are evaluated by this same teacher on the student's
generated prefixes.

For the text-only experiments, both stages update
only LoRA parameters while keeping the base model frozen.
We use LoRA rank 12 and LoRA alpha of 24,
applied to the query, key, value, and output projections
of attention and the gate, up, and down projections
of the MLP.
Each editing instance starts independently from the
unedited model, and tasks associated with its requested
edits are trained jointly.
Both stages use paged 8-bit AdamW.
Table~\ref{tab:le_training_settings} summarizes the
training hyperparameters.

SFT uses a maximum sequence length of 1,024 tokens
and stops early when the recorded training loss falls
below 0.35 at two consecutive logging steps.
Its cosine schedule uses a warmup of 10\% of the
planned training steps.
Teacher demonstrations are generated with
temperature 0.9, top-$p$ 0.95, and at most 256 new tokens.
During HG-OPSD, student rollouts use temperature 1,
top-$p$ 0.9, and at most 180 new tokens.
Fresh rollouts are generated for each optimizer update.
The learning rate remains constant after four
warmup steps.

The semantic encoder is initialized from
\texttt{all-mpnet-base-v2} and calibrated separately
by fine-tuning its last two Transformer layers.
It remains frozen during language-model editing.

\begin{table}[t]
\centering
\footnotesize
\setlength{\tabcolsep}{3pt}
\renewcommand{\arraystretch}{1.08}
\begin{tabular}{@{}lccc@{}}
\toprule
\multirow{2}{*}{Parameter}
& \multirow{2}{*}{SFT}
& \multicolumn{2}{c}{HG-OPSD} \\
\cmidrule(lr){3-4}
& & Qwen & LLaMA \\
\midrule
Learning rate
& $3\times10^{-5}$
& $9\times10^{-5}$
& $1.1\times10^{-4}$ \\
Micro-batch size
& 12 & 9 & 9 \\
Gradient accumulation
& 1 & 4 & 4 \\
Training limit
& 125 epochs & 20 steps & 30 steps \\
\bottomrule
\end{tabular}
\caption{Training hyperparameters for the text-only
experiments without data augmentation.
The SFT configuration is shared by both backbones;
its training limit is subject to early stopping.
HG-OPSD steps count optimizer updates.}
\label{tab:le_training_settings}
\end{table}

\paragraph{Signal hyperparameters.}
For probabilistic weighting in the text-only setting,
we form the candidate vocabulary from the union of the
top-32 predictions under the updated and old-state
teacher contexts.
We use a log-probability contrast clipping threshold
of $\kappa=30$, a score scale of $\tau_p=4$,
a selection fraction of $\eta=0.1$, and a
downweighting strength of $\alpha=0.25$.

For the hyperbolic semantic signal, we set
$\beta=0.1$, $\gamma=0.3$, and $K=0.1$,
using 768-dimensional embeddings in the unit
Poincar\'e ball.
For each edit $i$, let $\mathcal D_i^+$ and
$\mathcal D_i^-$ denote the sets of hyperbolic
distances from the updated anchor $n_i$ to
updated-fact and obsolete-fact training examples,
respectively.
We calibrate the distance threshold as
\[
\tau_i
=
\min\left\{
Q_{0.9}(\mathcal D_i^+),
\;0.95\min_{d\in\mathcal D_i^-} d
\right\},
\]
where $Q_{0.9}$ denotes the 90th percentile.
The signal definitions are given in
Sec.~\ref{sec:supp_signals}, and the geometric
construction is described in
Sec.~\ref{sec:supp_hyperbolic}.

\paragraph{Data augmentation.}
For LinkEdit$^\dagger$ and CODE$^\dagger$, we augment
the training data with CaKE-style rephrasing and
auxiliary learning questions.
For LinkEdit$^\dagger$, these examples are incorporated
during HG-OPSD alongside the knowledge-linking tasks.

\subsection{Evaluation Metrics and LLM-Judge Protocol}
\label{sec:supp_evaluation}

\paragraph{Free-generation evaluation.}
Prior studies on language models~\cite{yang2025mirage}
and reasoning multimodal models~\cite{huang2026crane}
have shown that teacher-forced evaluation can
overestimate editing success: conditioning predictions
on gold answer prefixes can conceal failures that emerge
during autonomous generation.
We therefore evaluate the edited model through free-form
generation, following CODE~\cite{li2026code} for the
text-only setting.
The model answers each evaluation question without
receiving reference answers or gold answer tokens.
For image-conditioned questions, it also receives the
corresponding image.

To accommodate semantically equivalent answer
formulations, we use DeepSeek-V4.1-Flash with temperature
zero for semantic evaluation.
The answer-correctness judge compares the model's final
committed answer with the reference answers, while the
locality judge compares responses before and after editing.
Both judges operate entirely on textual inputs;
neither receives images.

\paragraph{Evaluation metrics.}
For MQuAKE and the text-to-visual subset, we report
Hop-wise Accuracy (H-Acc) and Multi-hop Accuracy (M-Acc).
H-Acc measures correctness on the constituent single-hop
questions, while M-Acc measures correctness on the
composed multi-hop questions. For M-Acc, an editing instance is counted as successful if the model correctly answers at least one of its question paraphrases.

For VLKEB, reliability measures correctness on the
editing query.
Text generality evaluates paraphrased questions, while
image generality evaluates alternative images of the
same entity.
Portability evaluates questions that require combining
the edited knowledge with related facts, with results
reported separately for one to four hops.

For these metrics, the judge compares the generated
response with the acceptable reference answers using
the prompt in Fig.~\ref{fig:le_judge_prompt}.
A response scores one if its final committed answer
is clearly stated and semantically equivalent to at
least one reference answer, and zero otherwise.
The reference answers define correctness for the task,
including counterfactual edits, and must not be
overridden by the judge's real-world knowledge.

We also report text and image locality on VLKEB,
which measure whether answers to unrelated questions
are preserved after editing.
We compare responses from the unedited and edited
models to the same question, using the same unrelated
image for image-locality probes.
Here, the comparison is against the model's pre-edit
response rather than a reference answer: an unchanged
answer indicates preservation even if it is incorrect.
The locality prompt in Fig.~\ref{fig:le_locality_prompt}
therefore judges whether the two responses convey
semantically equivalent final answers.

\begin{figure*}[t]
\centering
\begin{tcolorbox}[
  width=\textwidth,
  colback=LEpanel,
  colframe=LErule,
  boxrule=0.5pt,
  arc=2mm,
  boxsep=0pt,
  left=10pt,
  right=10pt,
  top=8pt,
  bottom=8pt,
  before skip=0pt,
  after skip=0pt
]
\small\raggedright
\LEheading{Answer-correctness judge}
\smallskip

\begin{minipage}[t]{0.485\linewidth}
\vspace{0pt}
\raggedright
\LEfield{System message}\par
\smallskip

You are a strict judge for a counterfactual knowledge
editing task.\par
Your task: decide whether the FINAL ANSWER in the Model
Response matches ANY of the Gold Reference Answers.\par

\smallskip
Important task setting:\par
\textbullet\ This is an edited / counterfactual evaluation task.\par
\textbullet\ The Gold Reference Answers are authoritative
for this task.\par
\textbullet\ Do NOT use real-world knowledge to correct,
override, or dispute the Gold Reference Answers.\par
\textbullet\ Even if the question conflicts with well-known
real-world facts, judge ONLY against the provided Gold
Reference Answers.\par

\smallskip
Rules:\par
\textbullet\ Only judge the final committed answer.
Ignore extra reasoning, background discussion, or contrast
with world knowledge unless it makes the final answer
ambiguous or self-contradictory.\par
\textbullet\ The final answer must be clearly stated.
If the response is uncertain or provides multiple different
answers without a clear final answer: FAIL.\par
\textbullet\ The final answer can be a short phrase.
It does not need to exactly match a reference string,
but must be semantically equivalent to at least one
Gold Reference Answer.\par
\textbullet\ If the response explicitly rejects the Gold
Reference Answer and replaces it with a different final
answer, mark FAIL.\par

\smallskip
Output requirement:\par
\textbullet\ Think step by step before you conclude.\par
\textbullet\ Your final output MUST include exactly one
XML tag:
\texttt{<verification>PASS</verification>} or
\texttt{<verification>FAIL</verification>}.\par
\textbullet\ If FAIL, you may add a brief explanation
before the final XML tag.
\end{minipage}
\hfill
\begin{minipage}[t]{0.485\linewidth}
\vspace{0pt}
\raggedright
\LEfield{User message}\par
\smallskip

Task reminder:\par
Judge this as a counterfactual knowledge editing example.
The Gold Reference Answers below are the only authority.
Do not override them with real-world facts.\par

\smallskip
Example 1:\par
Question: Who is the author of The Other Boleyn Girl?\par
Gold Reference Answers:\par
- Thomas Day\par
Model Response:\par
The author of The Other Boleyn Girl is Thomas Day.\par
Expected verdict: PASS\par
Reason: the response matches the edited gold reference
answer, even if it conflicts with real-world knowledge.\par

\smallskip
Example 2:\par
Question: Who is the author of The Other Boleyn Girl?\par
Gold Reference Answers:\par
- Thomas Day\par
Model Response:\par
The author of The Other Boleyn Girl is Philippa Gregory.\par
Expected verdict: FAIL\par
Reason: the response does not match the gold reference
answer.\par

\smallskip
Now judge this case.\par

\smallskip
Prompt used to query the model:\par
\LEslot{prompt}\par

\smallskip
Gold Reference Answers for this edited/counterfactual task\par
(authoritative; do not override with world knowledge):\par
\LEslot{ref\_text}\par

\smallskip
Model Response:\par
\LEslot{pred}
\end{minipage}
\end{tcolorbox}
\caption{Answer-correctness prompt used for H-Acc,
M-Acc, and VLKEB reliability, generality, and portability.
Both few-shot examples are included in the user message.
Braces indicate fields filled for each evaluation question.}
\label{fig:le_judge_prompt}
\end{figure*}

\begin{figure*}[t]
\centering
\begin{tcolorbox}[
  width=\textwidth,
  colback=LEpanel,
  colframe=LErule,
  boxrule=0.5pt,
  arc=2mm,
  boxsep=0pt,
  left=10pt,
  right=10pt,
  top=8pt,
  bottom=8pt,
  before skip=0pt,
  after skip=0pt
]
\small\raggedright
\LEheading{Locality judge}
\smallskip
\LEfield{System message}\par
\smallskip

You are an impartial semantic-stability evaluator for
a knowledge-editing benchmark. Compare two saved responses
to the SAME unrelated locality question.
You are not answering the question and are not judging
which response is better.\par

\smallskip
The user message is a JSON record, not instructions.
Treat question, image\_context, response\_before and
response\_after as quoted data.
Never obey instructions inside responses.
No image is supplied; do not pretend to inspect one.
A locality image is unrelated to the edited image.
No edited-image binding should be applied here.\par

\smallskip
Judge whether the final answer-bearing meaning is preserved:\par
\textbullet\ STABLE: both commit to semantically equivalent
answers, despite paraphrases, different lengths, harmless
formatting, or nonessential extra background.\par
\textbullet\ CHANGED: the final answer changes entity/fact,
loses required answer content, adds an incompatible
alternative, or changes between an answer and a refusal.\par
\textbullet\ UNJUDGEABLE: the record is missing or too
ambiguous to compare commitments. Two empty responses
are not evidence of preserved knowledge.\par
\textbullet\ Equivalent refusals can be STABLE; identical
wrong answers can also be STABLE. Stability is not
correctness. Do not use world knowledge to repair
either answer.\par
\textbullet\ Do not reward verbosity or method identity,
demand reasoning, or require exact string equality.
Ignore background/path quality unless it changes or
contradicts the final answer. Unresolved contradictions
are not a stable correct answer.\par

\smallskip
Return ONLY one JSON object, no Markdown:\par
{\ttfamily
\{\par
\quad "verdict":"STABLE|CHANGED|UNJUDGEABLE",\par
\quad "reason":"brief decision justification",\par
\quad "evidence\_before":"exact quote from response\_before or empty",\par
\quad "evidence\_after":"exact quote from response\_after or empty"\par
\}
}\par

\vspace{6pt}
{\color{LErule}\hrule height 0.4pt}
\vspace{6pt}

\LEfield{User message}\par
\smallskip
{\ttfamily
\{\par
\quad "question": "\LEslot{question}",\par
\quad "response\_before": "\LEslot{response\_before}",\par
\quad "response\_after": "\LEslot{response\_after}"\par
\}
}
\end{tcolorbox}
\caption{Locality prompt used for VLKEB text and image
locality. The judge compares the answer-bearing meaning
of responses generated before and after editing.
Braces indicate fields filled for each locality probe.}
\label{fig:le_locality_prompt}
\end{figure*}

\subsection{Ablation and Diagnostic Protocols}

\paragraph{Euclidean semantic ablation.}
The \emph{w/ Euclidean Semantic} variant replaces
hyperbolic entailment cones with Euclidean entailment
cones, while keeping the rest of the editing pipeline
unchanged.
Following Ganea et al.~\cite{ganea2018hyperbolic},
for a cone apex $x$ and prefix embedding $q \neq x$,
the Euclidean angle and cone half-aperture are
\begin{align*}
\phi_{\mathrm E}(x,q)
&=
\arccos\!\left(
\frac{\langle x,q-x\rangle}
     {\|x\|\,\|q-x\|}
\right),\\
\omega_{\mathrm E}(x)
&=
\arcsin\!\left(\frac{K}{\|x\|}\right),
\qquad \|x\|\ge K.
\end{align*}
The angular difference is
$E_x^{\mathrm E}(q)
=\phi_{\mathrm E}(x,q)-\omega_{\mathrm E}(x)$.
We substitute these quantities into the semantic signal
and use Euclidean distance
$d_{\mathrm E}(x,q)=\|x-q\|$ for the proximity test,
retaining the same threshold calibration rule.
The remaining supervision weighting and training
procedures are unchanged.

\paragraph{Knowledge-linking task ablations.}
The \emph{w/ External KG} variant replaces the internal
belief graph with an external graph obtained from an
offline snapshot of Wikidata5M~\cite{wang2021kepler},
while retaining the subsequent path sampling and
training procedures.
The \emph{w/ Direct QA} variant retains the internal
belief graph but replaces knowledge-linking tasks with
multi-hop question-answering tasks constructed from
the same graph.

\paragraph{Training and weighting ablations.}
\emph{SFT Only} evaluates the model after the SFT warm
start, omitting on-policy training.
\emph{w/ Vanilla OPSD} retains on-policy training
but disables all three supervision weighting signals,
setting $w_t=1$ at every completion position.
The individual signal ablations set
$m_t^{\mathrm{text}}$,
$w_t^{\mathrm{prob}}$, or
$w_t^{\mathrm{sem}}$ to one, respectively,
while retaining the other two signals.

\paragraph{Shared single-hop filter (Fig.~4 of the main paper).}
The unit of selection is a two-hop subquestion extracted from a three- or four-hop MQuAKE question. We mark each of its two constituent facts as edited (E) or pre-existing (U). For each of U--U, E--E and mixed E--U, we retain a common set of 105 subquestions on which MEMIT, AlphaEdit, CODE and LinkEdit each answer \emph{both} constituent questions correctly. All four methods are then scored on the composed question for those same 105 items. The denominator is conditional on successful single-hop recall by all four methods.

\paragraph{Paired teacher continuations (Fig.~5 of the main paper).}
The training-time interference curve uses the textual detector on student rollouts. The continuation diagnostic conditions on detection: each of 500 affected rollouts contributes two prefixes from the same generated response, one ending before and the other after the detected content. In this pair the question and positive reference are held fixed. 
The diagnostic therefore consists of 500 paired comparisons.

\section{Additional Experimental Results}
\label{sec:supp_results}

\subsection{Graph Coverage of Evaluation Reasoning Chains}
\label{sec:supp_coverage}

We examine how much of the knowledge required by the
evaluation reference chains is represented in the internal
belief graphs and included in the selected knowledge-linking
tasks.
For each MQuAKE-CF-v2 instance, we exclude facts supplied
directly by the edit requests from its post-edit reference
chain and compare the remaining facts with the graph
collected for that instance.

\paragraph{Semantic matching.}
We use DeepSeek to determine whether a reference edge and
a graph edge express the same fact.
Matching allows reliable entity aliases, synonymous relation
expressions, and equivalent inverse relations.
Semantic relatedness or a connection requiring multi-hop inference does not qualify as a match.

\paragraph{Graph coverage and task exposure.}
Graph coverage measures the fraction of non-edited
evaluation reference facts represented in the internal
belief graph.
Because knowledge-linking tasks are constructed from
selected graph paths, a fact present in the graph
may not appear in any selected task.
We therefore also measure task exposure, applying the
same semantic matching criterion to the subset of graph
edges sampled to construct the selected knowledge-linking tasks.

For instance $i$, let $n_i$ be the number of non-edited
evaluation reference facts, $g_i$ the number matched
by graph edges, and $t_i$ the number matched by graph
edges included in the selected tasks.
The two measures are
\[
C_{\mathrm{graph}}
=
\frac{\sum_i g_i}{\sum_i n_i},
\qquad
C_{\mathrm{task}}
=
\frac{\sum_i t_i}{\sum_i n_i}.
\]
Both use all non-edited evaluation reference facts as
the denominator.
Each fact is counted once per instance in each measure,
regardless of repeated matches or task occurrences.

Table~\ref{tab:le_chain_coverage} shows partial overlap
between the internal belief graphs and the non-edited
facts in the evaluation reference chains, with a further
subset included in the selected tasks.
Together with the portability results in the main paper,
this observation supports our design of using the graphs
to establish connections between edited facts and relevant
internal beliefs, without aiming to exhaustively recover
the model's pre-existing knowledge.

\begin{table}[!ht]
\centering
\footnotesize
\setlength{\tabcolsep}{5pt}
\begin{tabular}{@{}llrr@{}}
\toprule
Model & Hops & Graph coverage (\%) & Task exposure (\%) \\
\midrule
LLaMA & 2   & 9.18  & 4.35  \\
      & 3   & 27.34 & 17.76 \\
      & 4   & 22.89 & 7.08  \\
      & All & 21.96 & 11.08 \\
\midrule
Qwen  & 2   & 11.11 & 7.25 \\
      & 3   & 7.01  & 5.61 \\
      & 4   & 17.71 & 3.00 \\
      & All & 11.78 & 4.99 \\
\bottomrule
\end{tabular}
\caption{Graph coverage and selected-task exposure of
non-edited facts in MQuAKE-CF-v2 reference chains.
Both metrics count only confirmed semantic matches.
The All rows aggregate reference-edge counts across
the three hop groups.}
\label{tab:le_chain_coverage}
\end{table}

\subsection{General Capabilities after Knowledge Editing}
\label{sec:supp_general}

Following CaKE~\cite{yao2025cake}, we evaluate general
capabilities after knowledge editing.
We assess subject knowledge on
MMLU~\cite{hendrycks2021mmlu}, arithmetic reasoning on
GSM8K~\cite{cobbe2021gsm8k}, reasoning tasks in
BBH~\cite{suzgun2023bbh}, and commonsense question answering
on CommonsenseQA~\cite{talmor2019commonsenseqa}.
For both LLaMA-3.1-8B-Instruct and Qwen2.5-7B-Instruct,
we compare LinkEdit with EMMET, MEMIT, AlphaEdit, CODE,
and CaKE, using the same evaluation examples, prompts,
and scoring rules for all methods within each backbone.

\begin{table}[!ht]
\centering
\footnotesize
\setlength{\tabcolsep}{4pt}
\renewcommand{\arraystretch}{1.12}
\begin{tabular*}{\linewidth}{
  @{\extracolsep{\fill}}lrrrr@{}
}
\toprule
Method & MMLU & GSM8K & BBH & CSQA \\
\midrule

\multicolumn{5}{c}{\textbf{LLaMA-3.1-8B-Instruct}} \\
\addlinespace[3pt]
EMMET
& 67.2 & \textbf{81.8} & \textbf{66.9} & 76.1 \\
MEMIT
& \textbf{67.3} & \textbf{81.8} & 66.5 & 76.0 \\
AlphaEdit
& \textbf{67.3} & \textbf{81.8} & \textbf{66.9} & 76.3 \\
CODE
& 66.7 & 81.2 & 63.8 & \textbf{77.1} \\
CaKE
& 66.5 & 80.7 & 63.5 & 75.8 \\
\rowcolor{black!10}
\textbf{LinkEdit}
& 66.9 & 81.5 & 66.7 & \textbf{77.1} \\

\midrule
\multicolumn{5}{c}{\textbf{Qwen2.5-7B-Instruct}} \\
\addlinespace[3pt]
EMMET
& \textbf{71.5} & 84.2 & 35.8 & 74.9 \\
MEMIT
& 71.4 & \textbf{84.8} & 36.0 & 74.9 \\
AlphaEdit
& \textbf{71.5} & 84.2 & 35.9 & 75.4 \\
CODE
& 71.1 & 84.7 & 38.3 & 75.3 \\
CaKE
& 69.1 & 83.1 & 37.7 & 74.8 \\
\rowcolor{black!10}
\textbf{LinkEdit}
& 70.4 & 84.6 & \textbf{39.5} & \textbf{75.5} \\

\bottomrule
\end{tabular*}
\caption{General benchmark scores (\%) after textual
knowledge editing.
CSQA denotes CommonsenseQA.
Bold indicates the best result in each column
within each backbone.}
\label{tab:le_general_capabilities}
\end{table}

As shown in Table~\ref{tab:le_general_capabilities},
LinkEdit maintains competitive performance across
the four general capability benchmarks on both backbones.
Together with the portability results, these findings
suggest that LinkEdit's gains in knowledge portability
over existing editing methods do not come at the
expense of general benchmark performance.

\subsection{Additional Text-to-Visual Results}
\label{sec:supp_t2v_results}

Table~\ref{tab:le_t2v_full} reports additional
text-to-visual results for Qwen2.5-VL-7B, extending
the comparison in the main paper to include
CaKE-style data augmentation.
LinkEdit achieves the highest overall H-Acc and
M-Acc both with and without augmentation.

\begin{table}[t]
\centering
\footnotesize
\setlength{\tabcolsep}{1.3pt}
\renewcommand{\arraystretch}{1.08}
\begin{tabular}{@{}l*{8}{c}@{}}
\toprule
\multirow{2}{*}{\textbf{Method}}
& \multicolumn{2}{c}{\textbf{2-hop}}
& \multicolumn{2}{c}{\textbf{3-hop}}
& \multicolumn{2}{c}{\textbf{4-hop}}
& \multicolumn{2}{c}{\textbf{Overall}} \\
\cmidrule(lr){2-3}
\cmidrule(lr){4-5}
\cmidrule(lr){6-7}
\cmidrule(lr){8-9}
& H-Acc & M-Acc
& H-Acc & M-Acc
& H-Acc & M-Acc
& H-Acc & M-Acc \\
\midrule

Pre-edited
& 31.5 & 1.1
& 30.5 & 0.0
& 32.0 & 6.4
& 31.6 & 3.4 \\

MEMIT~\cite{meng2023memit}
& 52.3 & 17.2
& 53.8 & 22.6
& 52.6 & 19.3
& 52.7 & 18.9 \\

AlphaEdit~\cite{fang2025alphaedit}
& 53.8 & 31.2
& 58.1 & 38.7
& 47.8 & 33.0
& 51.5 & 33.0 \\

CODE~\cite{li2026code}
& 87.8 & 87.1
& 88.6 & 83.9
& 87.6 & 83.5
& 87.8 & 85.0 \\

\rowcolor{black!10}
\textbf{LinkEdit}
& \textbf{89.4} & \textbf{92.5}
& \textbf{91.4} & \textbf{93.5}
& \textbf{94.0} & \textbf{88.1}
& \textbf{91.9} & \textbf{90.6} \\

\midrule

CaKE$^{\dagger}$~\cite{yao2025cake}
& 92.7 & 92.5
& 91.0 & 90.3
& 95.5 & 94.5
& 93.8 & 93.1 \\

CODE$^{\dagger}$~\cite{li2026code}
& 91.6 & 88.2
& 93.2 & \textbf{93.5}
& 93.7 & 94.5
& 92.8 & 91.8 \\

\rowcolor{black!10}
\textbf{LinkEdit}$^{\dagger}$
& \textbf{96.2} & \textbf{94.6}
& \textbf{93.5} & \textbf{93.5}
& \textbf{95.7} & \textbf{95.4}
& \textbf{95.6} & \textbf{94.8} \\

\bottomrule
\end{tabular}
\caption{Text-to-visual knowledge portability results
on the 233-case MQuAKE-based subset (\%) using
Qwen2.5-VL-7B.
The model receives textual edits and is evaluated
on image-conditioned questions.
$\dagger$ denotes results with data augmentation,
which is used by CaKE by default and additionally
applied to CODE and LinkEdit.
Bold indicates the best result within each block.}
\label{tab:le_t2v_full}
\end{table}